\documentclass[11pt,a4paper]{article}

\usepackage[T1]{fontenc}
\usepackage[utf8]{inputenc}
\usepackage{mathpazo}
\usepackage[margin=1.0in,top=0.95in,bottom=0.98in,headheight=22pt]{geometry}
\usepackage{microtype}
\usepackage{placeins}
\usepackage{graphicx}
\usepackage{booktabs}
\usepackage{multirow}
\usepackage{amsmath,amssymb}
\usepackage[table]{xcolor}
\usepackage{fancyhdr}
\usepackage{titlesec}
\usepackage{caption}
\usepackage{subcaption}
\usepackage[round]{natbib}
\usepackage{hyperref}

\definecolor{ethblue}{HTML}{1D4ED8}
\definecolor{ethslate}{HTML}{334155}
\definecolor{ethsage}{HTML}{ECF5F0}
\definecolor{ethrule}{HTML}{CBD5E1}

\hypersetup{
  colorlinks=true,
  linkcolor=ethblue,
  citecolor=ethblue,
  urlcolor=ethblue,
  pdftitle={OROS-3D: Adapting a Forest Foundation Model to Sparse Airborne LiDAR on Steep Terrain},
  pdfauthor={Sansar Raj Meena, Ankit Singh, Athif Sayyaf, Saurabh Singh, Xiaochuan Tang}
}

\renewcommand{\headrulewidth}{0.4pt}
\renewcommand{\headrule}{\hbox to\headwidth{\color{ethrule}\leaders\hrule height \headrulewidth\hfill}}

\titleformat{\section}{\large\bfseries}{\thesection.}{0.6em}{}
\titleformat{\subsection}{\normalsize\bfseries}{\thesubsection.}{0.5em}{}
\titlespacing*{\section}{0pt}{1.35em}{0.55em}
\titlespacing*{\subsection}{0pt}{1.05em}{0.35em}

\newcommand{\best}[1]{\textbf{#1}}
\newcommand{\subrule}{\arrayrulecolor{black!18}\midrule\arrayrulecolor{black}}

\begin{document}
\thispagestyle{plain}

\noindent{\LARGE\bfseries OROS-3D: Adapting a Forest Foundation Model to\\[0.18em]
Sparse Airborne LiDAR on Steep Terrain\par}
\vspace{0.9em}

\noindent{\normalsize\bfseries
Sansar Raj Meena$^{1,2,3,*}$,\; Ankit Singh$^{1}$,\; Athif Sayyaf$^{1}$,\; Saurabh Singh$^{1}$,\; Xiaochuan Tang$^{4}$\par}
\vspace{0.55em}

\noindent{\small\color{ethslate}
$^{1}$National Institute of Oceanography and Applied Geophysics (OGS), Borgo Grotta Gigante 42/C, 34010 Sgonico, Italy\\
$^{2}$Machine Intelligence and Slope Stability Laboratory (MISS-Lab), Dept.\ of Geosciences, University of Padova, Padua, Italy\\
$^{3}$Center for Remote Sensing, Department of Earth and Environment, Boston University, Boston, MA, USA\\
$^{4}$State Key Laboratory of Geohazard Prevention and Geoenvironment Protection (SKLGP), Chengdu University of Technology, Chengdu, China\\
$^{*}$Corresponding author: \texttt{smeena@ogs.it} \quad (ORCID: 0000-0001-6175-6491)\par}
\vspace{1.05em}

\begin{abstract}
Laser scans from aircraft can show the ground beneath a forest, but only if the points that hit the ground are separated from those that hit the vegetation. This is hardest on steep slopes in sparse scans, where only a few points per square metre are recorded. Terrain models of such slopes are needed to study landslides and debris flows. We ask whether a deep-learning model that was pretrained on forest scans, ForPT, can be prepared for this task by further training on airborne scans without manual labels. We trained it on 3,203~km$^2$ of open data from Switzerland, Slovenia and France in two ways: with its original method, and with a new method, OROS-3D. In OROS-3D, the network sees a thinned scan and learns to give the same output as an unchanged copy that sees the dense scan. Each model then learned to separate ground from vegetation from the same small set of labelled scans. We tested the models on scans thinned to 4 points per square metre and measured the height error (RMSE) of the terrain models on slopes of 30$^\circ$ or more. Both ways of further training clearly reduced the error, and the original method already gave most of the gain. At 21 randomly drawn sites in the French Alps and Corsica, the mean error fell from 85.5~cm for ForPT to 66.1~cm with the original method and 61.5~cm with OROS-3D. At 12 other sites from surveys of six countries, both methods also reduced the error, but OROS-3D was not shown to be better than the original method. We also tested 3D-JEPA (joint-embedding prediction), a training objective in which the network predicts the internal features of the unchanged copy. It gave no clear benefit over the simpler objective of ForPT. For sparse scans of steep forest, further training on airborne data thus matters more than the choice of the training method.
\end{abstract}


\section{Introduction}
\label{sec:intro}
Airborne laser scanning (ALS) can measure the ground surface beneath a forest. The digital terrain models derived from it are a basic data source for the study of landslides, rockfall and debris flows, and for research on the processes that shape steep land \citep{jaboyedoff2012lidar,tarolli2014topography}. They also reveal landforms that forest hides in aerial images, such as old landslides \citep{vandeneeckhaut2007lidar}. Several European countries now publish national laser surveys as open data, so terrain models can be made for large mountain areas at little cost.

A terrain model is only as good as the separation of ground and non-ground points behind it. Each laser return must be labelled as ground or as something else, such as a tree or a shrub. The non-ground points are removed, and the remaining points give the height of the bare surface. This step, called ground filtering, is hardest on steep, forested slopes. There the canopy intercepts many pulses, few returns come from the ground, and the terrain itself changes height over short distances. Field checks illustrate both effects. In a mountainous conifer forest, the mean height error was 16~cm in clear-cut areas and 31~cm in uncut forest \citep{reutebuch2003accuracy}. In another study, the error on slopes of about 25$^\circ$ was estimated to be twice that on nearly flat ground \citep{hodgson2004accuracy}. The problem is greatest in sparse surveys, where a single wrongly labelled point can shift the surface over several square metres.

Classical filters label the points with geometric rules. Progressive morphological filters remove objects that rise above the lowest points around them, in windows of growing size \citep{zhang2003pmf}. Other filters start from a coarse triangulated surface and add points that lie close to it \citep{axelsson2000tin}, or simulate a cloth that settles on the inverted point cloud \citep{zhang2016csf}. These rules assume that the ground is smoother than the objects on it. A rock face or a narrow gully can break this assumption, and a low shrub on a slope can satisfy it. The choice of the filter and its settings therefore matters, as comparisons of filter algorithms have shown \citep{sithole2004filters}.

Deep networks can learn such cases from examples, but they need labelled data that represent the target terrain. Large pretrained models reduce this need. They first learn the structure of point clouds from large amounts of data and are then fine-tuned for a task with few labels. Two recent models are relevant here. ForPT was pretrained without labels on about 160~km$^2$ of airborne, drone and mobile forest scans \citep{yue2026forpt}. MALiBU3D was trained with labels on 2,213~km$^2$ of French airborne data \citep{geist2026malibu3d}. Both perform well on data similar to their training data. It is less clear how they perform on steep terrain when the scan is sparse.

Two gaps motivate this work. The first concerns point density. The authors of ForPT name robustness to changes in density as an open problem, and our tests confirm it. We used ForPT without further training of the network to separate ground, wood and leaves in dense forest scans with about 3,900 points per square metre. When these scans were thinned to 15 points per square metre, the mean overlap between predicted and true classes fell from 81.6 to 67.2\,\%. The second gap concerns evaluation. If a model is tested on a thinned scan and compared with a terrain model made from equally thinned ground points, the error caused by the missing points stays hidden. In addition, a model that was adapted to sparse data should be compared with models that were also fine-tuned on sparse data. Otherwise it remains unclear whether a gain comes from the adaptation or only from fine-tuning on thinned scans.

We address the first gap with OROS-3D (from the Greek \emph{\'oros}, mountain). The method continues the training of ForPT on unlabelled ALS data and uses two copies of the network. The teacher stays fixed and sees the dense scan. The student sees a thinned and partly hidden version of the same place and learns to reproduce what the teacher found. The dense scan thus acts as the training signal for the sparse one, and no manual labels are needed. We tested three training objectives. The simple version uses only a prototype loss, the type of objective with which ForPT itself was trained: the student must sort each point into the same group of similar features as the teacher. The full version adds a loss that predicts the teacher's internal features, which we call 3D-JEPA, and a loss that predicts the local shape of the terrain. A third version uses the 3D-JEPA loss alone. We address the second gap with a fixed full-density reference and with the same thinned fine-tuning for all main models.

\begin{figure}[!t]
  \centering
  \includegraphics[width=1\textwidth]{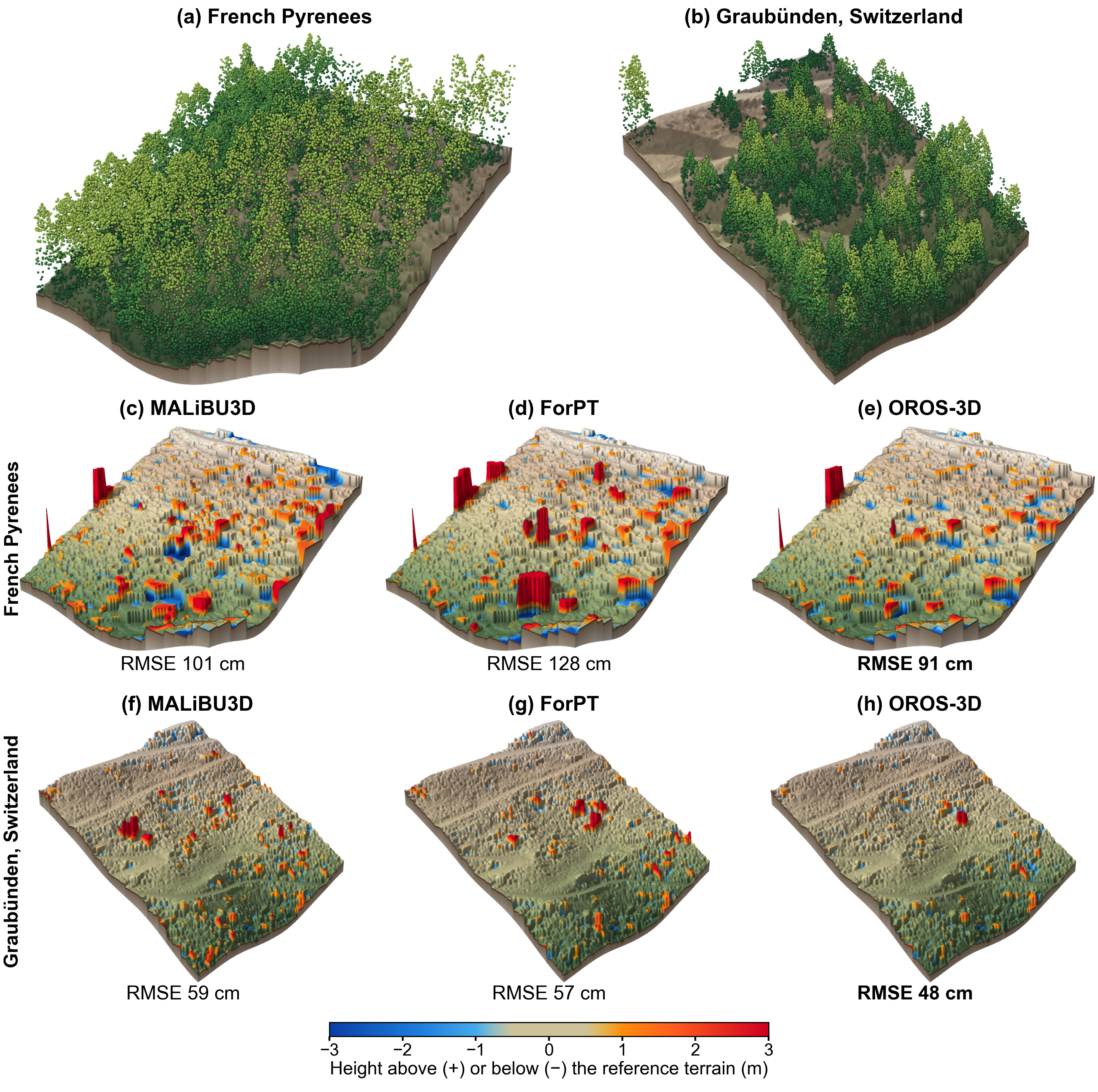}
  \caption{\textbf{Terrain models from sparse laser scans of steep, forested slopes.} (a, b) Vegetation points of the scans, thinned to 4 points per square metre, on the reference terrain. Lighter green marks taller vegetation. (c--h) Terrain models made from the points that each network labels as ground, for the French Pyrenees (c--e) and Graub\"unden (f--h). All networks were fine-tuned on thinned scans. The terrain is coloured by elevation. Strong colours mark errors: red and orange where the model lies above the reference, and blue where it lies below. A model lies too high where vegetation was labelled as ground or where a gap was filled from a higher cell. Errors under 0.5~m keep the terrain colour. Errors are shown for the cells that have a reference height. The other cells (57\,\% in the Pyrenees, 16\,\% in Graub\"unden) repeat the height and error of the nearest such cell and do not count in the RMSE. The numbers give the steep RMSE of the window, which measures 120~$\times$~120~m. We chose the two windows because they show how the gain arises. They show one of the three fine-tuning runs and a separate scoring pass. Figure~\ref{fig:sites} gives the errors at the first 12 sites.}
  \label{fig:maps}
\end{figure}

The contributions of this paper are as follows:
\begin{itemize}
\item \textbf{Further training on airborne data makes ForPT much better in sparse scans of steep terrain.} No manual labels are needed for this step. At 4 points per square metre, OROS-3D has a lower mean error than ForPT and MALiBU3D over 12 sites from surveys of six countries. The result was confirmed at 21 new sites, which we drew at random after OROS-3D had been trained. Figure~\ref{fig:maps} illustrates the gain over ForPT.
\item \textbf{The original training method gives most of this gain.} We trained ForPT with its own method on the same data as a control. OROS-3D was not shown to be better than this control at the 12 sites.
\item \textbf{More complex training objectives did not help.} We compared the prototype loss with 3D-JEPA alone and with the combination of all three losses, at full scale and with repeated fine-tuning. We found no clear difference in the terrain error.
\item \textbf{A test that shows the full error.} We compare the terrain models with those of the full-density surveys and report the error that remains when all retained points are labelled correctly. This separates errors of the network from the loss of information caused by thinning.
\item \textbf{The gain has limits.} It is largest in sparse scans and small or absent at full density. For dense forest scans, the original ForPT can be the better choice.
\end{itemize}

\section{Related work}
\label{sec:related}
\subsection{Ground filtering of airborne laser scans}
Ground filters have been developed for more than two decades, and \citet{meng2010ground} review their critical issues. Most operational filters belong to the groups described above: morphological filters, surface-based filters that densify a triangulated network, and cloth simulation. An experimental comparison found that filters which estimate local surfaces perform best \citep{sithole2004filters}. Later versions were adapted to forested areas \citep{zhao2016ptd}. These filters need no training data and are easy to interpret, but their parameters often have to be adjusted to the terrain.

Learning-based filters replace the fixed rules by a classifier. \citet{hu2016deep} converted the surroundings of each point into an image and classified it with a convolutional network. Networks that work directly on points or on sparse grids followed, and OpenGF provides a large public data set for training and comparing them on ground filtering \citep{qin2021opengf}. The quality of the final terrain model also depends on the terrain, the point density and the interpolation between ground points \citep{guo2010interpolation}. We therefore evaluate the interpolated terrain model as well as the point labels.

\subsection{Networks and pretraining for point clouds}
PointNet++ introduced hierarchical feature learning directly on points \citep{qi2017pointnetpp}. Its authors already observed that networks trained at one density lose accuracy at another. Later networks used convolutions defined on points \citep{thomas2019kpconv} or on sparse grids \citep{choy2019minkowski}. Recent models are often transformers. Point Transformer~V3 orders the points along space-filling curves, which makes large neighbourhoods affordable \citep{wu2024ptv3}. LitePT combines sparse convolutions with attention and needs far fewer parameters \citep{yue2026litept}. ForPT uses LitePT, and MALiBU3D uses Point Transformer~V3.

Pretraining without labels has been studied with several objectives. PointContrast brings the features of the same point in two overlapping views together \citep{xie2020pointcontrast}. Point-MAE reconstructs hidden parts of a point cloud \citep{pang2022pointmae}. Sonata uses self-distillation \citep{wu2025sonata}, and ForPT applies the approach of Sonata to forest scans.

\subsection{Self-distillation and joint-embedding prediction}
In self-distillation, a student network learns to match the output of a teacher network that sees a different view of the same input. In image models such as DINO, the teacher is a slowly moving average of the student \citep{caron2021dino,oquab2024dinov2}. A common objective assigns each feature to a set of learned prototypes and asks the student to predict this assignment \citep{caron2020swav}. Sonata and ForPT follow this scheme. OROS-3D differs in two main respects: the teacher never changes, and the two views differ in density. Only the student sees sparse data.

A joint-embedding predictive architecture (JEPA) predicts the internal features of hidden parts of the input, without reconstructing the input itself \citep{assran2023ijepa}. Point-JEPA and 3D-JEPA transferred this idea to point clouds \citep{saito2024pointjepa,hu20243djepa}. They predict the features of target blocks from a context block of the same cloud. We use the name 3D-JEPA for one of our losses. It differs from the earlier work because our student sees a thinned and masked view and predicts the features of a fixed teacher that sees the dense view.

\section{Method}
\label{sec:method}
\subsection{Overview}
\begin{figure}[!t]
  \centering
  \includegraphics[width=1\textwidth]{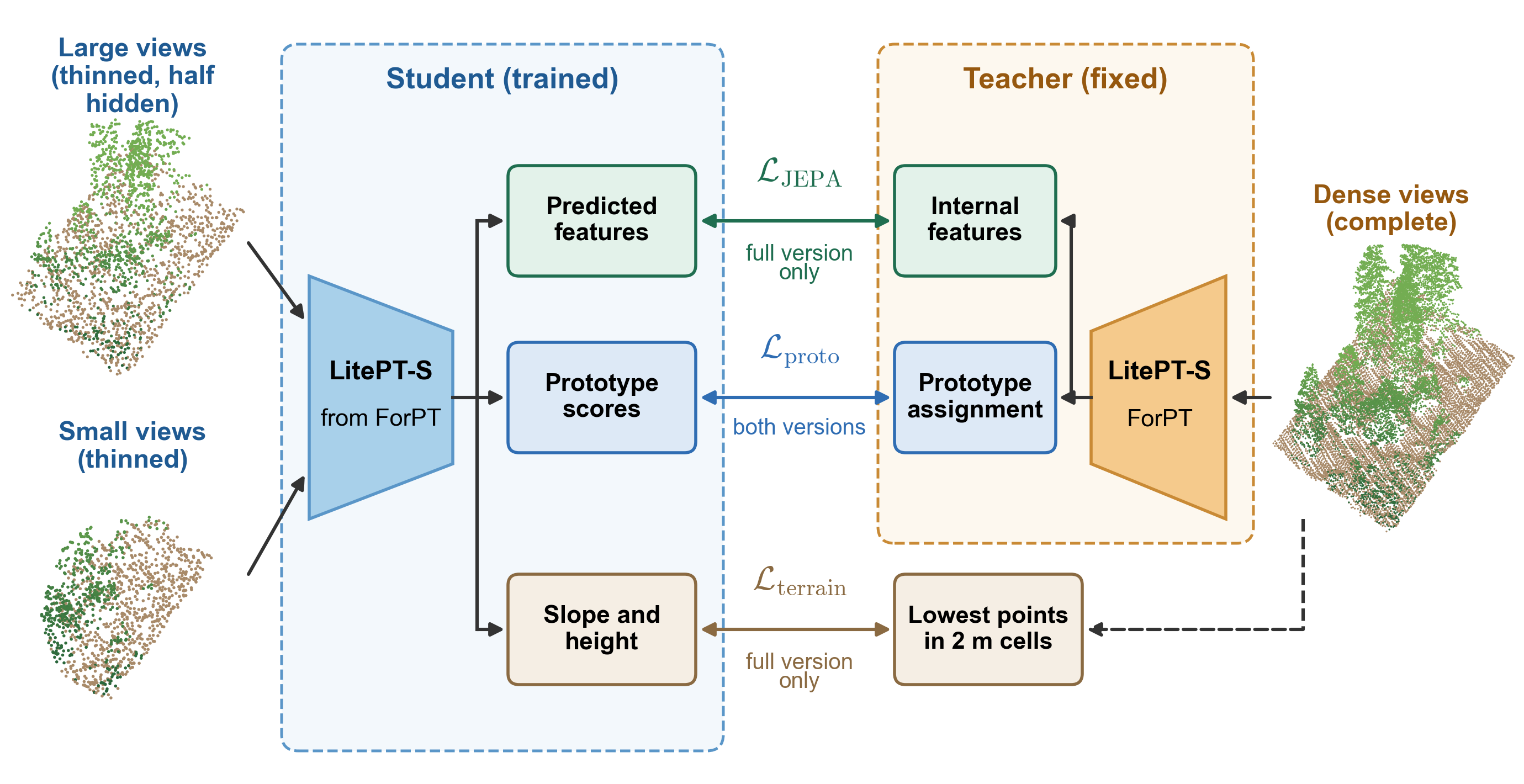}
  \caption{\textbf{Adaptation without labels.} The student sees thinned views, and the teacher sees complete dense views of the same place. Both networks start from ForPT; only the student is trained. Its output is compared with that of the teacher at matching points. The labels in the figure refer to the full and the simple version: both use the prototype loss, and only the full version adds the 3D-JEPA and terrain losses. The JEPA-only version (not shown) uses the 3D-JEPA loss alone. The dashed arrow marks a target that is calculated directly from the dense points. After the adaptation only the student network is kept. The point clouds show a window of 28~$\times$~28~m in the Swiss Alps for illustration.}
  \label{fig:method}
\end{figure}

Figure~\ref{fig:method} shows the method. The teacher and the student network both start as identical copies of the released ForPT encoder. For each training window, the teacher processes dense views, while the student usually processes thinned or partly hidden views. Points of the two views that lie at the same place are matched, and the student is trained to agree with the teacher at these places. After the adaptation, the teacher and all auxiliary layers are removed. The student encoder is then used like the original ForPT encoder: a final layer is added, and the network is fine-tuned for the task.

\subsection{Network}
\label{sec:network}
Teacher and student use the LitePT-S architecture of ForPT \citep{yue2026litept,yue2026forpt}. It has 12.4 million parameters in five stages, with sparse convolutions and attention layers that encode the positions of the points. The input is resampled to a grid of 5~cm. We use only the coordinates of the points, without colour or intensity, because these attributes differ between surveys. We did not change the architecture. Differences between OROS-3D and ForPT therefore arise from the additional training, not from the network design.

\subsection{Views with different point densities}
\label{sec:views}
Each training example is a window of 28~$\times$~28~m, cut from a block of 100~$\times$~100~m. The teacher receives two dense views. Each view contains the nearest 40--100\,\% of the points of the window around a random centre, with at most 32,768 points. After resampling, these views have about 19--20 points per square metre on average. They are neither thinned nor masked.

The student receives two large views and four small views, and each small view is cut from the first large view and has 10--40\,\% of its points. One density level is drawn for each window and shared by all its student views:
\begin{itemize}
\item no thinning, for 20\,\% of the windows, to help the network retain what it knows about dense data;
\item moderate thinning, for 45\,\% of the windows, which keeps 30--60\,\% of the points;
\item strong thinning, for 35\,\% of the windows, which keeps 14--30\,\% of the points.
\end{itemize}
The points to keep are drawn at random, with probabilities that imitate two properties of real surveys. First, fewer points are kept between scan lines than along them. The lines repeat every 0.35--0.90~m at the moderate level and every 0.60--1.40~m at the strong level. Second, fewer points are kept in the middle and lower part of the canopy, because the crowns above them intercept the pulses. Where the canopy is taller than 5~m, the probability of keeping these points is reduced by 60\,\% (moderate) or 65\,\% (strong). In the two large student views, half of the occupied 5~cm cells are also hidden at random. The four small views are not masked.

The two sides thus differ systematically: the teacher always sees dense, complete views, while the student usually sees thinned or partly hidden ones. We call this a \emph{density-asymmetric} design. Section~\ref{sec:ablation} compares it with a symmetric design in which both sides are thinned.

\subsection{Training objective}
\label{sec:objective}
A student point $i$ and a teacher point $j$ are matched when their original coordinates lie within 0.32~m of each other. The losses are computed over these matches for three kinds of view pairs $b$: a large student view with the same large teacher view ($w_b=2/8$), a large student view with the other large teacher view ($w_b=2/8$), and the small student views with the large teacher views ($w_b=4/8$). The total loss is
\begin{equation}
\mathcal{L} = \lambda_J \sum_{b} w_b\,\mathcal{L}_{\mathrm{JEPA}}^{(b)} + \lambda_P \sum_{b} w_b\,\mathcal{L}_{\mathrm{proto}}^{(b)} + \lambda_G\,\mathcal{L}_{\mathrm{terrain}} .
\label{eq:loss}
\end{equation}
The terrain loss uses only the first kind of pair. The \textbf{full version} uses the weights $(\lambda_J,\lambda_P,\lambda_G)=(1.0,\,0.25,\,0.25)$. The \textbf{simple version} uses $(0,\,0.25,\,0)$, which leaves only the prototype loss. The \textbf{JEPA-only version} uses $(1.0,\,0,\,0)$, which leaves only the 3D-JEPA loss.

\textbf{Prototype loss.} The network compares each feature with 3,376 prototypes, which are learned reference vectors. The teacher assigns every point to these prototypes. The Sinkhorn--Knopp method balances the assignments, so that not all points fall on a few prototypes \citep{caron2020swav}. The student predicts the assignment, and the loss is the cross-entropy
\begin{equation}
\mathcal{L}_{\mathrm{proto}} = -\sum_{k=1}^{3376} q_{T,j}^{(k)}\,\log p_{S,i}^{(k)} ,
\end{equation}
averaged over the matched points. Here $q_{T,j}$ is the teacher's assignment (temperature 0.05) and $p_{S,i}$ the student's prediction (temperature 0.1).

\textbf{3D-JEPA loss.} The prototypes reduce each feature to a set of group memberships. The 3D-JEPA loss instead uses the continuous features. Let $\mathbf{z}_{T,j}$ be the normalized feature of the teacher and $\mathbf{h}_{S,i}$ that of the student. A small two-layer network $\phi$ predicts the teacher feature as $\hat{\mathbf{z}}_{S,i}=\mathbf{h}_{S,i}+\phi(\mathbf{h}_{S,i})$. The loss combines the difference in value and in direction:
\begin{equation}
\mathcal{L}_{\mathrm{JEPA}} = \tfrac{1}{2}\,\mathrm{SmoothL1}(\hat{\mathbf{z}}_{S,i},\mathbf{z}_{T,j}) + \tfrac{1}{2}\bigl(1-\cos(\hat{\mathbf{z}}_{S,i},\mathbf{z}_{T,j})\bigr),
\end{equation}
with $\beta=0.5$ in the SmoothL1 term.

\textbf{Terrain loss.} The third loss asks the student for two simple properties of the terrain. We take the lowest point in each 2~m cell of the dense window as a rough ground surface $z_{\min}$; empty cells receive the median height of the filled cells. For each point we then calculate
\begin{equation}
g_1 = \frac{\lVert\nabla z_{\min}\rVert}{\sqrt{1+\lVert\nabla z_{\min}\rVert^2}}, \qquad
g_2 = \min\!\left(\frac{\ln\bigl(1+\max(z-z_{\min},0)\bigr)}{3.5},\,1.5\right).
\end{equation}
The first value is the sine of the slope, and the second is a scaled height above the rough surface. The student predicts both values with a SmoothL1 loss ($\beta=0.10$). The targets are calculated from all points and use no ground labels. They are only a rough description of the terrain, because the lowest point in a cell can still lie on vegetation.

\subsection{Fixed teacher}
\label{sec:teacher}
In standard self-distillation, the weights of the teacher follow those of the student as a moving average, $\theta_T \leftarrow m\,\theta_T + (1-m)\,\theta_S$ with $m$ close to 1. In our case this carries a risk. The student is trained on sparse and masked data, and a teacher that follows it can gradually lose its knowledge of dense data. We therefore set $m=1$: the teacher keeps the ForPT weights during the whole training.

Early runs supported this choice. In three runs the teacher changed during training. On forest scans thinned to 15 points per square metre, a classifier on these networks reached a mean class overlap (mIoU, Section~\ref{sec:metrics}) of 49.3, 49.9 and 64.2\,\%, compared with 66.6\,\% for ForPT in the same test. A fixed teacher alone was not sufficient either: a run with a fixed teacher but without thinning reached 63.9\,\%. These runs also differed in other settings. They motivated our design but do not prove that a fixed teacher is better. Training from random weights with strong thinning and masking failed completely, and the prototype loss stayed at the value of a uniform guess.

\subsection{Training}
\label{sec:training}
We trained the full and the simple version for 8 and for 24 epochs, where one epoch uses one window from every block of the adaptation data. We refer to these four models as Full-8, Full-24, Simple-8 and Simple-24. The 24-epoch runs started again from ForPT and are not continuations of the 8-epoch runs. \textbf{Full-24 is our main model, and ``OROS-3D'' without further detail refers to it.} We made this choice before any result of a 24-epoch model existed. After the comparison of these models was complete, we also trained the JEPA-only version for 24 epochs (JEPA-24).

All runs used the same random seed, a batch of 64 windows and a peak learning rate of $4\times10^{-4}$. The learning rate rises during the first 8\,\% of the steps and then falls (one-cycle schedule). Runs of the same length used the same order of windows, so they differ only in their losses. Training ran on eight NVIDIA RTX PRO 6000 Blackwell GPUs. The 8-epoch runs have 40,040 steps and took 12 and 12.6~hours, and the 24-epoch runs have 120,120 steps and took 36 (Simple-24), 38 (Full-24) and 33~hours (JEPA-24). The five runs together used about 1,050 GPU-hours. Because each epoch uses only one small window of each block, we estimate that 8 epochs see at most 48\,\% of the area and 24 epochs at most 86\,\%.

\section{Data}
\label{sec:data}
\subsection{Adaptation data}
\label{sec:corpus}
The adaptation uses open national ALS surveys of Slovenia, Switzerland and France (Table~\ref{tab:corpus}). We selected 9,005 tiles of 1~km$^2$ and excluded older surveys with about one point per square metre, because the teacher needs dense input. Each tile was cut into at most 36 separate blocks of 100~$\times$~100~m. This gave 320,327 blocks with a total area of 3,203~km$^2$ and 70 billion points, or 22 points per square metre on average. The area is about 20 times that used to pretrain ForPT and 1.4 times that of MALiBU3D.

\begin{table}[!t]
  \centering
  \caption{\textbf{Adaptation data.} Tiles measure 1~km$^2$. The share refers to the area of the 320,327 blocks; the values are rounded.}
  \label{tab:corpus}
  \small
  \begin{tabular}{@{}lllrr@{}}
    \toprule
    \textbf{Country} & \textbf{Region} & \textbf{Survey} & \textbf{Tiles} & \textbf{Share of area (\%)} \\
    \midrule
    Slovenia & whole selection & GURS & 3,116 & 35.0 \\
    Switzerland & whole selection & swissSURFACE3D & 2,922 & 32.8 \\
    France & northern Brittany & LiDAR HD & 1,905 & 20.5 \\
    France & south-west and western Pyrenees & LiDAR HD & 1,046 & 11.6 \\
    France & French Alps & LiDAR HD & 16 & 0.2 \\
    \midrule
    \textbf{Total} & & & \textbf{9,005} & \textbf{100} \\
    \bottomrule
  \end{tabular}
\end{table}

The data are not purely mountainous. About a fifth of the area is gently sloping land in Brittany, and the French Alps contribute only 0.2\,\%. We grouped the tiles by the slope that a tenth of their terrain exceeds and by their forest cover. Steep tiles with little forest (slope of at least 25$^\circ$, forest cover below 35\,\%) make up 938~km$^2$, other steep tiles (at least 18$^\circ$) 1,355~km$^2$, and gentle or mixed tiles 910~km$^2$.

\subsection{Test sites}
\label{sec:sites}
We tested the models at 12 sites (Table~\ref{tab:sites}). Each site consists of four windows of 120~$\times$~120~m, so there are 48 windows in total. Six sites lie in Swiss and Slovenian regions that also supplied adaptation data. The other six lie outside the adaptation regions: two in Germany, one in Poland, one in New Zealand, one in Corsica and one in the French Pyrenees and their foothills. Within each of these six sites, the four windows are spread over 11 to 727~km. The two French sites belong to the same national survey as the French adaptation data.

The mean density of the sites is 11.5 to 48.9 points per square metre. The sites range from steep mountains to lowland, and the share of points on slopes of 30$^\circ$ or more ranges from 0.5\,\% to 61.4\,\%. The main measure uses only the steep parts of each site.

\begin{table}[!htbp]
  \centering
  \caption{\textbf{The 12 test sites.} Steep share is the percentage of labelled points on slopes of 30$^\circ$ or more (mean of the four windows, range in brackets). Steep cells are all 1~m reference cells on slopes of 30$^\circ$ or more in the four windows; windows with fewer than 20 are not scored. Distance is from the nearest test tile of the site to the nearest adaptation tile (between centres). $^{a}$One of these windows lies in Thuringia. $^{b}$One of the four windows lies just across the Dutch border.}
  \label{tab:sites}
  \footnotesize
  \setlength{\tabcolsep}{4pt}
  \begin{tabular}{@{}lllrr@{}}
    \toprule
    \textbf{Site} & \textbf{Location} & \textbf{Steep share (\%)} & \textbf{Steep cells} & \textbf{Distance (km)} \\
    \midrule
    Obwalden & Switzerland & 10.4 (0.6--36.4) & 4,719 & 6.7 \\
    Graub\"unden 1 & Switzerland & 22.4 (14.2--31.2) & 12,432 & 6.7 \\
    Graub\"unden 2 & Switzerland & 48.6 (4.2--68.1) & 22,911 & 6.7 \\
    Borovnica & Central Slovenia & 35.3 (8.2--52.5) & 7,667 & 6.7 \\
    Ivan\v{c}na Gorica & Central Slovenia & 3.4 (0.0--11.9) & 1,230 & 6.7 \\
    Morav\v{c}e & Central Slovenia & 4.4 (2.6--5.7) & 2,537 & 6.7 \\
    \midrule
    Pyrenees & Ari\`ege, Haute-Garonne, France & 44.6 (11.3--85.4) & 8,481 & 178 \\
    Corsica & France & 61.4 (33.7--97.9) & 33,614 & 393 \\
    Saxony & Vogtland (3)$^{a}$, Leipzig lowland (1), Germany & 5.6 (0.0--18.1) & 2,753 & 417 \\
    Lower Rhine & North Rhine-Westphalia survey, Germany$^{b}$ & 0.5 (0.1--0.9) & 195 & 402 \\
    Upper Silesia & Gliwice area, Poland & 2.6 (0.0--6.6) & 1,538 & 492 \\
    New Zealand & Auckland (2), Canterbury, West Coast & 10.9 (0.0--36.9) & 5,905 & 17,976 \\
    \bottomrule
  \end{tabular}
\end{table}

\subsection{New test sites}
\label{sec:newsites}
We had already looked at the 12 sites while choosing settings (Section~\ref{sec:limits}). We therefore added a second set of sites before any model was scored on it. By then the full and the simple versions had been trained. JEPA-24 was trained later, and the training of continued ForPT was still running. We chose eight steep regions: six in the French Alps, one in Corsica and one in the mountains of Saxony. Three sites were drawn at random in each region. A site again consists of four windows of 120~$\times$~120~m, taken from tiles in random order. We kept a window if its survey labels include enough ground and vegetation points, if it has at least 8 points per square metre and if at least 500 of its 1~m cells contain ground points on slopes of 30$^\circ$ or more. No model was used in the selection. The three Saxon sites had to be dropped, because none of their 50 candidate windows had enough labelled points. This leaves 21 sites with 84 windows, 18 sites in the Alps and three in Corsica.

The new sites are more difficult than the first 12: even perfect labels leave a larger error there (Section~\ref{sec:newresults}). One reason may be that the rule asks for steep ground. They belong to the French national survey, which also supplied part of the adaptation data. The nearest adaptation tile is 28 to 486~km from a site, and all sites were drawn at least 2~km from every fine-tuning tile. The survey has 12 to 60 points per square metre in these windows. MALiBU3D was trained on the same national survey, and we could not check whether its training data include these places.

\subsection{Fine-tuning data and spatial separation}
\label{sec:ftdata}
For the terrain tests at both sets of sites, all networks were trained on the same 24 labelled tiles: 12 in Switzerland, 5 in Slovenia and 7 in France. They provide 240 training and 48 validation patches. The labels come from the mapping agencies.

No test tile was used for adaptation or fine-tuning. The following distances concern the first 12 sites. The shortest distance between the centres of a test tile and an adaptation tile is 6.7~km, in Switzerland and Slovenia. It is 178~km for the Pyrenees and 393~km for Corsica. The centres of the fine-tuning tiles are at least 5.0~km from those of the test tiles. The fine-tuning tiles themselves are also not part of the adaptation data, but 23 of the 24 directly adjoin adaptation tiles. Our models had therefore already seen terrain next to the fine-tuning data. We could not check whether the original training data of ForPT and MALiBU3D include our test sites. MALiBU3D was trained on the French national survey, which covers two of the first 12 sites and all 21 new ones.

\subsection{Forest benchmark}
\label{sec:forestdata}
To see how the adaptation affects the recognition of forest structure, we also used FOR-instanceV2 \citep{xiang2025forestformer3d}. This public benchmark extends FOR-instance \citep{puliti2023forinstance} with drone, mobile and ground-based scans. We used the official split into 48 training, 17 validation and 29 test plots and separated three classes: ground, wood and leaves. The scans have about 3,900 points per square metre. We tested the models on these dense scans and on versions thinned at random to 50, 30 and 15 points per square metre. A further version with 15 points per square metre imitates scan lines and canopy shading in the same way as our training.

\section{Experimental setup}
\label{sec:setup}
\subsection{Fine-tuning}
\label{sec:ft}
For the terrain tests, each network received a new final layer that separates ground from vegetation. The whole network was then trained for 40 epochs on the 24 labelled tiles. The peak learning rate was $2\times10^{-4}$ for the pretrained network and $2\times10^{-3}$ for the final layer. We kept the version with the best validation result at full density. We used two kinds of fine-tuning:
\begin{itemize}
\item \textbf{Standard fine-tuning} uses the scans at full density, with random rotation, scaling, flipping and small shifts of the points.
\item \textbf{Thinned fine-tuning} also thins the training scans, with the three density levels of Section~\ref{sec:views} and the narrower line spacing.
\end{itemize}
Thinned fine-tuning is the basis of our main comparison. It was applied with the same thinning settings to ForPT, continued ForPT, MALiBU3D and our five full-scale models. A difference that remains after it cannot be explained by the fact that only one of the models had seen sparse scans. We repeated each fine-tuning of these models with three random seeds. The network without pretraining and the models from the smaller area had standard fine-tuning with one seed.

Three runs proved to be too few for the comparison of the training objectives (Section~\ref{sec:jepaalone}). We therefore repeated the thinned fine-tuning of Full-24, Simple-24, JEPA-24, ForPT, continued ForPT and MALiBU3D with ten other seeds. These ten runs are used for all results at the new sites unless stated otherwise. The main results at the 12 sites remain those of the three original runs.

We also tested pretrained networks without changing them. In this test, called \emph{fixed network} below, only the final layer is trained. It shows what information the pretrained features already contain. At the 12 sites we ran it for the full and simple versions and MALiBU3D, but not for the other models.

\subsection{Compared models}
\label{sec:baselines}
\textbf{ForPT} is the starting point of our adaptation and has the same architecture. The comparison with ForPT therefore shows the combined effect of our method and of the additional data. \textbf{Continued ForPT} separates the two. For this control we trained ForPT for a further 24 epochs on our adaptation data, with its published training code and settings: a teacher that follows the student, views that are not thinned, and a constant learning rate of $10^{-3}$. We also restored the published state of the optimizer. The data, the number of steps, the batch of 64 and the window of 28~m are those of our own runs. ForPT itself was trained with a batch of 128. \textbf{MALiBU3D} is a larger model with 46.2 million parameters. We used its version for geometry only, with its own grid of 10~cm and a batch of 4 instead of 8 patches, and did not tune it separately. A \textbf{network without pretraining} has the LitePT-S architecture and random initial weights.

As a \textbf{classical filter} we used the progressive morphological filter of \citet{zhang2003pmf}, with a height threshold that adapts to the slope and the same settings at all sites. The filter fills empty cells of its internal grid with the median height. Filling them from the nearest cell instead gives a similar error at 4 points per square metre (139 against 133~cm).

\subsection{Terrain models and error measures}
\label{sec:metrics}
All windows were tested at full density and after random thinning to 8 and 4 points per square metre. Every model received the same thinned points. One New Zealand window has fewer than 8 points per square metre and was left unchanged at this level.

For each window we built one reference terrain model with cells of 1~m. The reference height $z_{\mathrm{ref}}$ of a cell is the mean height of its ground points in the full-density survey, as labelled by the mapping agency. Points on buildings, water and noise were excluded. A model under test labels the points of the (thinned) scan. The points that it labels as ground give a second terrain model on the same grid. Cells without a ground point take the height of the nearest filled cell, so errors in gaps below the canopy count as well.

Our main measure is the root-mean-square error (RMSE) of the height on steep slopes,
\begin{equation}
\mathrm{RMSE}_{\mathrm{steep}} = \sqrt{\frac{1}{|S|}\sum_{c\in S}\bigl(\hat z(c)-z_{\mathrm{ref}}(c)\bigr)^2}\,,
\label{eq:rmse}
\end{equation}
where $S$ is the set of steep reference cells and $\hat z$ the height from the model under test. A cell is steep when at least half of its points lie on slopes of 30$^\circ$ or more. This slope is calculated from the lowest point in each 2~m cell of the full-density scan. The set $S$ is the same for all models and densities. A window is scored if it has at least 20 steep cells. At the first 12 sites this leaves 41 of the 48 windows and at least two for each site. All 84 windows of the new sites are scored. We average the windows of a site first and then the sites, so all sites have equal weight.

Thinning removes ground points, so even perfect labels give an error. We measured it by building the terrain model from the thinned ground points with their true labels. This \emph{perfect-label RMSE} is 15.1~cm at 8 and 25.5~cm at 4 points per square metre at the first 12 sites, and 33.7 and 48.3~cm at the new sites. The error above this value shows how much wrong labels add. It is not a strict lower limit, because the filling of empty cells depends on which points remain. At one site OROS-3D is 0.1~cm below it.

As a second measure we report the intersection over union (IoU) of the ground class for points on slopes of 30$^\circ$ or more, called \emph{steep IoU}. It measures the labels themselves, before any interpolation. For the forest benchmark we report the mean IoU of the three classes (mIoU).

\subsection{Statistical analysis}
\label{sec:stats}
Three fine-tuning runs at the same 12 sites are not 36 independent observations. We therefore averaged the runs for each site first and tested the 12 paired site values with the two-sided Wilcoxon signed-rank test \citep{wilcoxon1945individual}. We also report the Hodges--Lehmann estimate (HL), a typical site difference that is less sensitive to single sites than the mean \citep{hodges1963estimates}, and 95\,\% bootstrap intervals over the sites.

The main result rests on four comparisons at 4 points per square metre with thinned fine-tuning: steep RMSE and steep IoU, each against ForPT and against MALiBU3D. We corrected the $p$-values with the method of \citet{holm1979simple}, once for these four comparisons (Holm-4) and once for the 15 comparisons of the main model that we had made at the 12 sites before the new sites and the control were added (Holm-15). Unless stated otherwise, $p$-values in the text are Holm-15 values.

For the comparison of the full and the simple version we wrote down the main test before Simple-8 and the two 24-epoch runs were submitted. The result of Full-8 was already known. The plans were not registered publicly. The main test is steep RMSE at 4 points per square metre with thinned fine-tuning. The threshold is 0.05 for the 8-epoch pair and 0.025 for the 24-epoch pair, because the second pair asks the same question again. For the 24-epoch pair we estimated a probability of 0.85 of detecting a difference of 2~cm, 0.63 for 1.5~cm and 0.26 for 1~cm. The first plan also stated a rule for the case that the main test is not significant. The gain over ForPT would then be credited to what both versions share, provided that the simple version also has a lower error than ForPT, with a positive HL estimate and an interval above zero.

Site values at the new sites were analysed in the same way, with 21 instead of 12 paired values. Their $p$-values are uncorrected. For JEPA-24 and the new sites we fixed two further plans in writing. The first concerned the comparison of JEPA-24 with Simple-24 and with ForPT, with three fine-tuning runs each. The second concerned the ten repeated runs and was written after the result of the first was known. In the second plan the fine-tuning run is the unit of the test: we compared the ten run means of two models with the two-sided Mann--Whitney test and calculated a bootstrap interval that resamples both runs and sites. A model counts as better only if this interval lies above zero and $p<0.05$. We use this second kind of test and interval for the comparisons of the training objectives and of continued ForPT with ten runs. All other comparisons use the site values. The runs of MALiBU3D were added later and were not part of either plan.

The control with continued ForPT had its own plan, fixed before the control was trained. It has two main tests at the 12 sites: Simple-24 against continued ForPT, and continued ForPT against ForPT. We chose Simple-24 because it uses the same type of loss as ForPT. Each value is the mean of three fine-tuning runs and ten scoring passes with different point orders (Section~\ref{sec:repeat}), and the two $p$-values are corrected together. If the first test did not show a difference and the second showed a gain, the plan required us to withdraw the claim that our method is better. The comparison at the new sites was planned as a secondary result, before any score of the control existed but after the scores of the other models were known. It could not restore a withdrawn claim.

\section{Results}
\label{sec:results}
\subsection{Terrain error at 4 points per square metre}
\label{sec:main}
At 4 points per square metre, OROS-3D has a mean steep RMSE of 31.8~cm. ForPT reaches 36.5~cm and MALiBU3D 37.7~cm after the same thinned fine-tuning (Table~\ref{tab:main}). The mean gain is 4.8~cm (13\,\%) over ForPT and 6.0~cm (16\,\%) over MALiBU3D. Perfect labels would leave 25.5~cm. ForPT is thus 11.0~cm above the perfect-label RMSE and OROS-3D 6.2~cm, which is a reduction of about 43\,\%.

\begin{table}[!t]
  \centering
  \caption{\textbf{Steep RMSE at the 12 test sites (cm; lower is better).} All networks were fine-tuned with the same thinning settings (mean of three runs). The median is over the 12 sites. The last column counts the sites where OROS-3D has the lower error at 4 points per square metre.}
  \label{tab:main}
  \small
  \begin{tabular}{@{}lccccc@{}}
    \toprule
    & \multicolumn{2}{c}{\textbf{4 points/m$^2$}} & \textbf{8 points/m$^2$} & \textbf{Full density} & \textbf{Sites where} \\
    & mean & median & mean & mean & \textbf{OROS-3D is better} \\
    \midrule
    \textbf{OROS-3D} & 31.8 & 27.5 & 21.4 & 12.8 & --- \\
    OROS-3D, simple version & 31.9 & 24.8 & 21.3 & 13.0 & 5 of 12 \\
    ForPT & 36.5 & 28.9 & 26.5 & 12.5 & 11 of 12 \\
    MALiBU3D & 37.7 & 32.4 & 26.2 & 15.3 & 10 of 12 \\
    Classical filter & 133.0 & 62.6 & 86.8 & 16.6 & 11 of 12 \\
    \midrule
    \emph{Perfect labels} & \emph{25.5} & \emph{23.1} & \emph{15.1} & \emph{0.0} & --- \\
    \bottomrule
  \end{tabular}
\end{table}

OROS-3D has a lower error than ForPT at 11 of 12 sites and a lower error than MALiBU3D at 10. The steep IoU shows the same order: 89.6\,\% for OROS-3D, 88.4\,\% for ForPT and 87.2\,\% for MALiBU3D. All four main comparisons are significant after correction for 4 and for 15 comparisons (Table~\ref{tab:focal}).

\begin{table}[!htbp]
  \centering
  \caption{\textbf{The four main comparisons} of OROS-3D at 4 points per square metre with thinned fine-tuning. A positive gain means that OROS-3D is better, in cm for the RMSE and in percentage points for the IoU. HL is the Hodges--Lehmann estimate, a typical site difference that is less sensitive to single sites. The last four columns are $p$-values: uncorrected, corrected for 4 and for 15 comparisons, and of a simple sign test.}
  \label{tab:focal}
  \footnotesize
  \setlength{\tabcolsep}{3.2pt}
  \begin{tabular}{@{}llccccccccc@{}}
    \toprule
    \textbf{Metric} & \textbf{Compared with} & \textbf{Ours} & \textbf{Other} & \textbf{Gain} & \textbf{HL} & \textbf{Wins} & \textbf{Raw} $p$ & Holm-4 & Holm-15 & \textbf{Sign} $p$ \\
    \midrule
    Steep RMSE & ForPT & 31.75 & 36.51 & $+4.76$ & $+3.19$ & 11/12 & 0.0093 & 0.0146 & 0.0342 & 0.0063 \\
    Steep RMSE & MALiBU3D & 31.75 & 37.71 & $+5.96$ & $+5.54$ & 10/12 & 0.0034 & 0.0137 & 0.0273 & 0.0386 \\
    Steep IoU & ForPT & 89.55 & 88.43 & $+1.13$ & $+0.62$ & 10/12 & 0.0049 & 0.0146 & 0.0293 & 0.0386 \\
    Steep IoU & MALiBU3D & 89.55 & 87.20 & $+2.35$ & $+1.80$ & 11/12 & 0.0068 & 0.0146 & 0.0342 & 0.0063 \\
    \bottomrule
  \end{tabular}
\end{table}

The HL estimate of the gain over ForPT is 3.2~cm and thus smaller than the mean gain of 4.8~cm. The medians of the sites are also closer together than the means (27.5 and 28.9~cm). Both values show that difficult sites contribute more than typical ones. Table~\ref{tab:full} in the appendix lists all models, densities and measures.

\subsection{Differences between sites}
\label{sec:persite}
\begin{figure}[!t]
  \centering
  \includegraphics[width=0.86\textwidth]{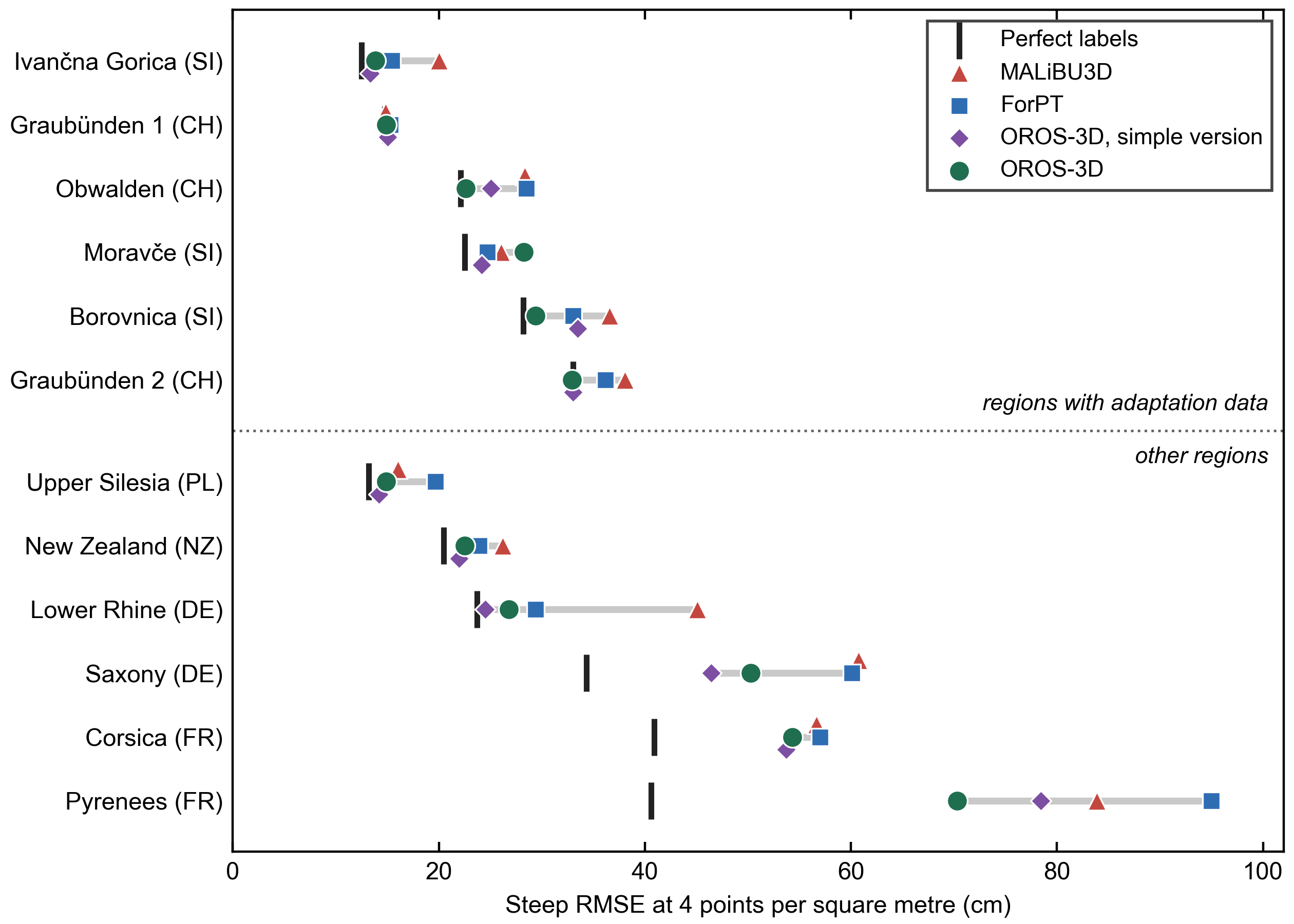}
  \caption{\textbf{Steep RMSE at the 12 test sites for scans with 4 points per square metre.} Values are means of three runs with thinned fine-tuning. Vertical bars mark the error that remains with perfect labels. Overlapping symbols are shifted slightly up or down. OROS-3D has a lower error than ForPT at 11 sites and than MALiBU3D at 10.}
  \label{fig:sites}
\end{figure}

Figure~\ref{fig:sites} shows the error at each site. The gain over ForPT is largest in the French Pyrenees (24.7~cm), where few pulses reach the ground. In two of the four windows, only 5 and 8\,\% of all points are labelled as ground, and 67 to 85\,\% of the points lie on steep slopes. ForPT has an error of 95.0~cm there and MALiBU3D 83.9~cm, compared with 70.3~cm for OROS-3D and 40.6~cm for perfect labels. This site supplies 43\,\% of the total gain over ForPT. Without it, the mean gain is 2.9~cm (95\,\% interval 1.1 to 4.9~cm), with a lower error at 10 of the remaining 11 sites. The terrain models in Fig.~\ref{fig:maps} show how such gains arise: ForPT labels small patches of vegetation as ground, and the terrain model then lies several metres too high there.

Saxony shows the second-largest gain (50.3 against 60.1~cm). It is also the only site at which the classical filter has a lower error than OROS-3D (48.4~cm). In Corsica, all pretrained models have similar errors between 53.6 and 57.0~cm, while perfect labels would give 40.9~cm. Dense scrub on steep slopes is a plausible reason, but we did not test it. In Morav\v{c}e, OROS-3D is worse than ForPT (28.3 against 24.7~cm), whereas the simple version is not (24.1~cm).

\begin{figure}[!t]
  \centering
  \includegraphics[width=1\textwidth]{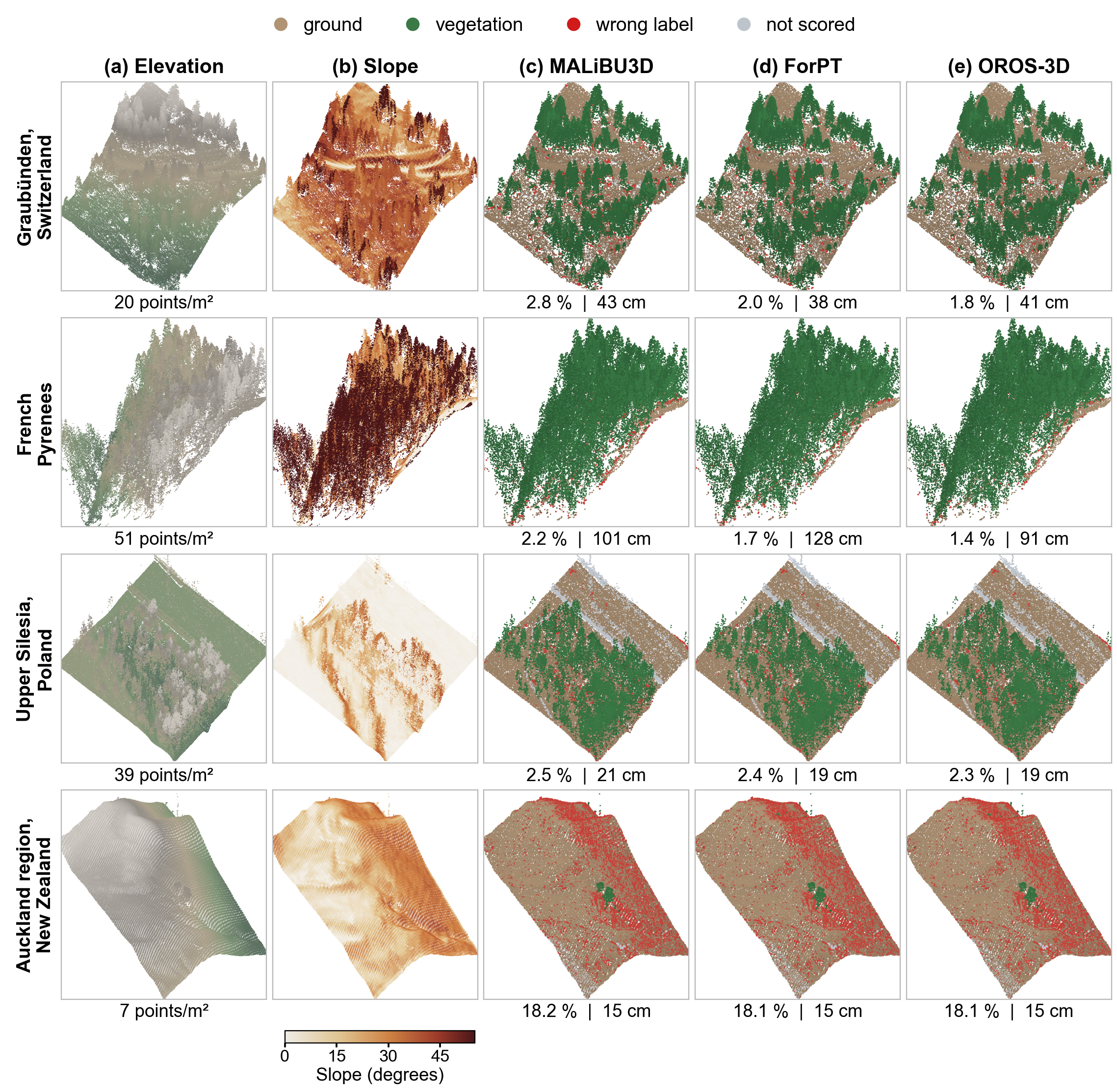}
  \caption{\textbf{Point labels in four test windows of 120~$\times$~120~m.} (a) Elevation and (b) slope of the full-density scan, with its point density. The slope is calculated from the lowest point in each 2~m cell. (c--e) Labels predicted from the scan thinned to 4 points per square metre, after thinned fine-tuning. The numbers give the share of wrongly labelled points and the steep RMSE of the window. All values are for one of the three fine-tuning runs and a separate scoring pass. The Pyrenees window is the same as in Fig.~\ref{fig:maps}; the Graub\"unden window is a different one.}
  \label{fig:plate}
\end{figure}

Figure~\ref{fig:plate} shows the labels themselves in four windows. In three of them, 1 to 3\,\% of the points are wrong, and most of these are vegetation points close to the ground that a model labels as ground. OROS-3D has the fewest wrong points in each of the three windows. A smaller share does not always give a better terrain model: in the Graub\"unden window, the steep RMSE of OROS-3D is 41~cm and that of ForPT 38~cm. Seven points in the crown of one tree, which OROS-3D labels as ground, cause this difference. Without them its error would be 37~cm. In the New Zealand window, all three models label about 18\,\% of the points as ground although the survey does not. These points lie only 6~cm above the reference terrain (median), probably in low vegetation, and the terrain error is therefore only 15~cm.

The Lower Rhine has only 182 steep cells in its three scored windows, so its value is uncertain. Without this site the mean errors are 32.2~cm for OROS-3D, 37.2~cm for ForPT and 37.0~cm for MALiBU3D. Two further subsets are informative, although we defined them after the 8-epoch results were known. At the seven sites where at least a tenth of the points are steep, OROS-3D reaches 35.3~cm and ForPT 41.3~cm, and OROS-3D is better at all seven. At the four sites from surveys that supplied no adaptation data (Germany, Poland, New Zealand), the mean gain over ForPT is 4.6~cm, with a lower error at all four. Three of these four sites have few steep cells.

\subsection{Effect of point density}
\label{sec:density}
\begin{figure}[!t]
  \centering
  \includegraphics[width=1\textwidth]{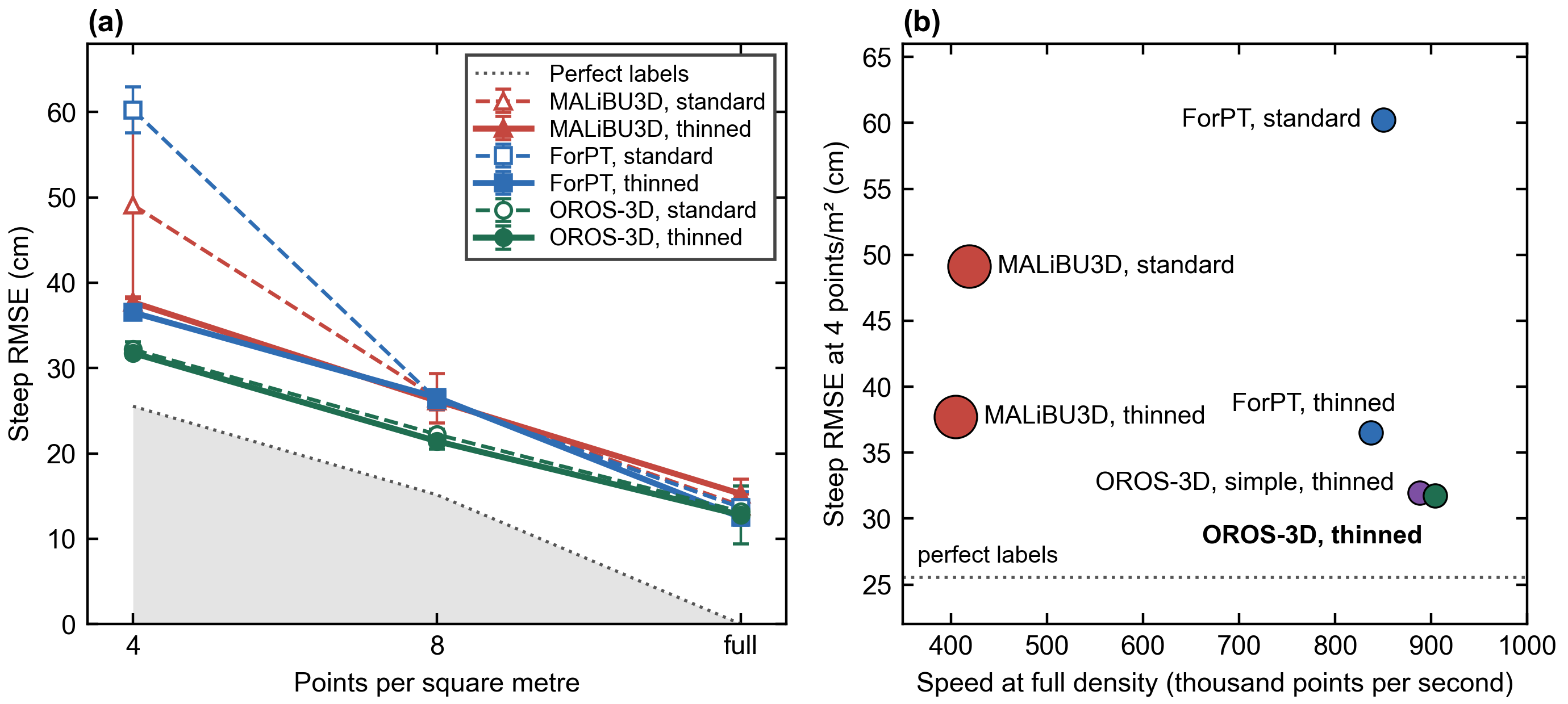}
  \caption{\textbf{Effect of point density and fine-tuning, and computing cost.} (a) Mean steep RMSE at the 12 sites. Open symbols and dashed lines: standard fine-tuning; filled symbols and solid lines: thinned fine-tuning. The grey area is the error that remains with perfect labels. Bars show the standard deviation of three runs. (b) Error at 4 points per square metre against processing speed at full density. The area of a circle is proportional to the peak graphics memory (1.15~GB for ForPT and OROS-3D, 3.79~GB for MALiBU3D).}
  \label{fig:density}
\end{figure}

The advantage of OROS-3D depends on the point density (Fig.~\ref{fig:density}a). At 8 points per square metre, the mean steep RMSE is 21.4~cm for OROS-3D and 26.5~cm for ForPT. This mean gain of 5.1~cm is as large as at 4 points per square metre, but it is less consistent. OROS-3D has the lower error at only 8 of 12 sites, the HL estimate is 1.7~cm, and Morav\v{c}e and the Pyrenees supply 80\,\% of the total. The difference is not significant ($p=0.22$; uncorrected 0.11). The ten later fine-tuning runs give a clearer picture: 21.2~cm for OROS-3D and 26.7~cm for ForPT, with a lower error at 11 of 12 sites (uncorrected $p=0.001$). At this density, three runs were thus too few for a firm conclusion. With the original three runs, OROS-3D also has a lower error than MALiBU3D (26.2~cm) at 10 of 12 sites, and the difference is significant ($p=0.024$).

At full density there is no gain over ForPT (12.8 against 12.5~cm). The three fine-tuning runs of OROS-3D also vary more there: one gives 16.6~cm and the others 11.5 and 10.2~cm. With ten runs the two models are again close (12.7 and 13.1~cm). All pretrained networks have a mean error of 12 to 16~cm at full density. Existing pretrained networks thus already handle these denser surveys well, and little is left to gain.

\subsection{Results at the new sites}
\label{sec:newresults}
\begin{figure}[!t]
  \centering
  \includegraphics[width=0.80\textwidth]{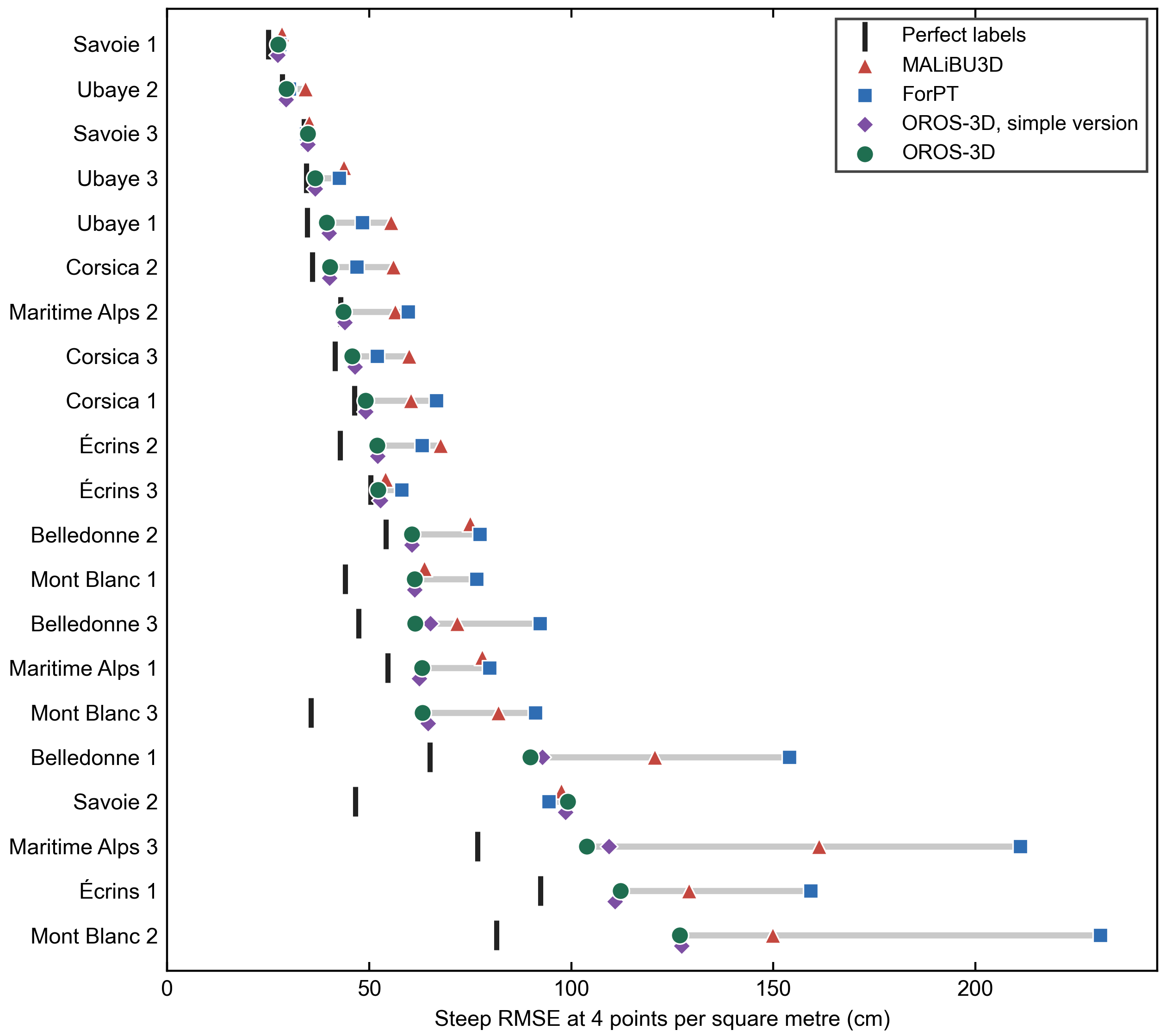}
  \caption{\textbf{Steep RMSE at the 21 new sites for scans with 4 points per square metre.} Values are means of ten runs with thinned fine-tuning. Vertical bars mark the error that remains with perfect labels. Overlapping symbols are shifted slightly up or down. The sites are ordered by the error of OROS-3D.}
  \label{fig:newsites}
\end{figure}

The gain over ForPT is larger at the 21 new sites (Table~\ref{tab:newsites} and Fig.~\ref{fig:newsites}). At 4 points per square metre, OROS-3D has a mean steep RMSE of 61.5~cm and ForPT 85.5~cm. The mean gain is 24.0~cm (95\,\% interval 12.1 to 38.5~cm), the HL estimate is 16.0~cm, and OROS-3D has the lower error at 19 of 21 sites ($p<0.001$). Each of the ten runs of OROS-3D has a lower mean error than each of the ten runs of ForPT. The steep IoU agrees: 80.4\,\% for OROS-3D and 77.5\,\% for ForPT, with a higher value at 20 of 21 sites. MALiBU3D reaches 75.2~cm. OROS-3D is 13.7~cm better on average (95\,\% interval 8.9 to 19.6~cm) and has the lower error at 20 of 21 sites ($p<0.001$).

\begin{table}[!t]
  \centering
  \caption{\textbf{Steep RMSE at the 21 new sites (cm; lower is better).} Values are means of ten fine-tuning runs with thinned scans; $\pm$ gives the standard deviation between the runs. The median is over the sites. The column ``Better than ForPT'' counts the sites with a lower error at 4 points per square metre. The last column shows the same ten runs at the first 12 sites; the values in Table~\ref{tab:main} come from the three original runs.}
  \label{tab:newsites}
  \small
  \resizebox{\textwidth}{!}{%
  \begin{tabular}{@{}lcccccc@{}}
    \toprule
    & \multicolumn{2}{c}{\textbf{4 points/m$^2$}} & \textbf{8 points/m$^2$} & \textbf{Full density} & \textbf{Better than} & \textbf{First 12 sites,} \\
    & mean & median & mean & mean & \textbf{ForPT} & \textbf{4 points/m$^2$} \\
    \midrule
    \textbf{OROS-3D} (Full-24) & 61.5{\scriptsize$\pm$2.3} & 52.1 & 49.8 & 29.1 & 19 of 21 & 31.8 \\
    OROS-3D, simple version (Simple-24) & 62.2{\scriptsize$\pm$2.3} & 52.7 & 49.4 & 28.1 & 19 of 21 & 31.4 \\
    OROS-3D, 3D-JEPA loss only (JEPA-24) & 63.1{\scriptsize$\pm$2.6} & 53.4 & 50.6 & 27.8 & 19 of 21 & 31.4 \\
    ForPT & 85.5{\scriptsize$\pm$4.3} & 66.6 & 58.9 & 31.9 & --- & 38.1 \\
    ForPT, continued on our data & 66.1{\scriptsize$\pm$1.4} & 54.3 & 49.9 & 26.5 & 18 of 21 & 34.8 \\
    MALiBU3D & 75.2{\scriptsize$\pm$3.4} & 63.7 & 53.2 & 26.6 & 12 of 21 & 39.1 \\
    \midrule
    \emph{Perfect labels} & \emph{48.3} & \emph{44.1} & \emph{33.7} & \emph{0.0} & --- & \emph{25.5} \\
    \bottomrule
  \end{tabular}}
\end{table}

All errors are about twice as large as at the first 12 sites. For OROS-3D, most of this difference does not come from the network, because perfect labels alone leave 48.3~cm, compared with 25.5~cm before. On steep ground, a gap between ground points can cause a large height error. OROS-3D reduces the part above the perfect-label value from 37.2 to 13.2~cm, or by about 64\,\%.

Again, a few difficult sites contribute much. Three sites, in the Maritime Alps, the Mont Blanc region and the Belledonne range, supply 55\,\% of the total gain. Without them the mean gain is 12.7~cm (95\,\% interval 7.4 to 18.8~cm), with a lower error at 16 of the remaining 18 sites. The only region without a gain is Savoie, where all models have nearly the same error.

At the new sites the gain is not limited to the sparsest scans. At 8 points per square metre the error falls from 58.9 to 49.8~cm (19 of 21 sites, $p<0.001$). At full density it falls from 31.9 to 29.1~cm (16 of 21 sites, $p=0.001$), a small but consistent gain that the first 12 sites did not show. The advantage over MALiBU3D also shrinks with density. It is 3.4~cm at 8 points per square metre (18 of 21 sites, $p=0.003$). At full density MALiBU3D has the lower mean error (26.6~cm) and is better at 12 of the 21 sites, but the difference is not significant ($p=0.06$).

\subsection{Effect of thinned fine-tuning}
\label{sec:ftresults}
Thinning the scans during fine-tuning helps ForPT and MALiBU3D greatly (Fig.~\ref{fig:density}a). At 4 points per square metre it lowers the mean steep RMSE of ForPT from 60.3 to 36.5~cm and that of MALiBU3D from 49.1 to 37.7~cm. For OROS-3D it changes little (32.2 and 31.8~cm), probably because the network has already learned to handle sparse scans during the adaptation. With standard fine-tuning, the gain over ForPT is therefore much larger (28.1~cm, 11 of 12 sites, $p=0.014$). Without thinned fine-tuning in the comparison, the benefit of the adaptation would have looked about six times as large.

The fixed network gives a similar picture. With only a new final layer, OROS-3D reaches 32.9~cm at 4 points per square metre. This is lower than ForPT (60.3~cm, $p=0.027$) and MALiBU3D (49.1~cm, $p=0.034$) after standard fine-tuning of the whole network. This test used one run of the final layer.

Pretraining makes a large difference with so few labels. The network without pretraining has an error of 190~cm at 4 points per square metre and 180~cm at full density. The classical filter reaches 133~cm at 4 points per square metre. A few sites with very large errors dominate this mean, with 448~cm in Borovnica and 342~cm in the Pyrenees; the median is 63~cm.

\subsection{Comparison of the training objectives}
\label{sec:control}
Table~\ref{tab:control} compares the full with the simple version. After 24 epochs, the mean steep RMSE at 4 points per square metre is 31.8~cm for the full and 31.9~cm for the simple version ($p=0.73$, uncorrected). After 8 epochs, the simple version has the lower mean (31.6 against 32.4~cm, $p=0.23$, uncorrected). Neither main test is significant. None of the other differences in steep RMSE or steep IoU at these 12 sites is significant either, at any density and with either kind of fine-tuning.

\begin{table}[!htbp]
  \centering
  \caption{\textbf{Full against simple training (steep RMSE, cm).} Densities are in points per square metre. The difference is simple minus full, so positive values favour the full version; brackets give a 95\,\% bootstrap interval over the 12 sites. HL is the Hodges--Lehmann estimate and $p$ the uncorrected Wilcoxon value. The first row of each group is the test fixed in advance (threshold 0.025 for 24 epochs and 0.05 for 8); the others are descriptive.}
  \label{tab:control}
  \footnotesize
  \setlength{\tabcolsep}{5pt}
  \begin{tabular}{@{}llcccccc@{}}
    \toprule
    \textbf{Fine-tuning} & \textbf{Density} & \textbf{Full} & \textbf{Simple} & \textbf{Mean diff.\ [95\%]} & \textbf{HL} & \textbf{Full better} & $p$ \\
    \midrule
    \multicolumn{8}{@{}l}{\emph{24 epochs}} \\
    Thinned & \textbf{4 (main test)} & 31.75 & 31.95 & $+0.19$ [$-1.55$, $+2.14$] & $-0.25$ & 5/12 & 0.73 \\
    Thinned & 8 & 21.42 & 21.29 & $-0.13$ [$-1.00$, $+0.56$] & $+0.00$ & 7/12 & 1.00 \\
    Thinned & full density & 12.77 & 13.03 & $+0.26$ [$-1.39$, $+2.48$] & $-0.16$ & 6/12 & 0.73 \\
    Standard & 4 & 32.18 & 32.77 & $+0.59$ [$-0.72$, $+1.99$] & $+0.18$ & 7/12 & 0.47 \\
    Standard & 8 & 22.22 & 21.65 & $-0.58$ [$-1.64$, $+0.17$] & $-0.11$ & 4/12 & 0.23 \\
    Standard & full density & 13.16 & 12.66 & $-0.50$ [$-2.66$, $+0.86$] & $+0.21$ & 9/12 & 0.30 \\
    \subrule
    \multicolumn{8}{@{}l}{\emph{8 epochs}} \\
    Thinned & \textbf{4 (main test)} & 32.43 & 31.62 & $-0.81$ [$-1.84$, $+0.13$] & $-0.65$ & 4/12 & 0.23 \\
    Thinned & 8 & 21.16 & 20.96 & $-0.20$ [$-0.63$, $+0.20$] & $-0.11$ & 5/12 & 0.62 \\
    Thinned & full density & 11.67 & 11.68 & $+0.01$ [$-0.56$, $+0.77$] & $-0.17$ & 4/12 & 0.27 \\
    Standard & 4 & 32.80 & 32.88 & $+0.07$ [$-0.38$, $+0.71$] & $-0.07$ & 6/12 & 0.62 \\
    Standard & 8 & 21.85 & 21.68 & $-0.17$ [$-0.58$, $+0.19$] & $-0.09$ & 4/12 & 0.42 \\
    Standard & full density & 13.09 & 12.76 & $-0.33$ [$-1.14$, $+0.37$] & $-0.19$ & 5/12 & 0.68 \\
    \bottomrule
  \end{tabular}
\end{table}

Both simple models also have a lower error than ForPT, at 12 of 12 sites after 8 epochs and at 11 of 12 after 24. The mean gains are 4.9~cm (95\,\% interval 2.0 to 8.9~cm) and 4.6~cm (2.0 to 7.7~cm). By the rule that we had fixed in advance, the gain over ForPT is therefore credited to what all four runs share and not to the added losses. The runs share the additional ALS data and our training method. Section~\ref{sec:contforpt} tests whether this method is better than that of ForPT. The 3D-JEPA and terrain losses together brought no demonstrated benefit after fine-tuning. This comparison does not separate the two losses, and a small effect in either direction could be missed with 12 sites and one training run per model.

Longer training changed little. From 8 to 24 epochs, the error of the full version fell by 0.7~cm and that of the simple version rose by 0.3~cm at 4 points per square metre (uncorrected $p=0.11$ and $0.91$). At 8 points per square metre and at full density, the 24-epoch models were not better than the 8-epoch models after thinned fine-tuning.

The added losses may still have an effect on the features themselves. In the fixed-network test at 4 points per square metre, the full version has a lower error than the simple one after 24 epochs (32.9 against 36.7~cm) and after 8 epochs (33.7 against 36.5~cm). The full version also has the lower error at the two other densities. The added losses may thus make the terrain easier to read from the features, but after fine-tuning we found no clear advantage. The evidence is weak: it is one run per model, and at 4 points per square metre after 24 epochs one site supplies most of the difference (uncorrected $p=0.034$, HL estimate 0.8~cm). At the new sites the full version again has the lowest fixed-network error (65.1~cm). JEPA-24 has nearly the same error as Simple-24 (69.1 and 69.2~cm).

\subsection{The 3D-JEPA loss alone}
\label{sec:jepaalone}
In the early tests on 40~km$^2$, the lowest error came from a run without the prototype loss (Section~\ref{sec:ablation}). The question therefore remained whether 3D-JEPA works better alone. We trained JEPA-24 to answer it and compared it with Simple-24 at the new sites.

The first result favoured 3D-JEPA. With three fine-tuning runs, JEPA-24 reached 61.4~cm and Simple-24 68.4~cm at 4 points per square metre, with a lower error at 17 of 21 sites ($p=0.002$ over the sites). By the rule of the first plan, JEPA-24 was better. However, almost the whole difference came from one of the three runs of Simple-24, with an error of 82.0~cm. The other two runs gave 61.9 and 61.2~cm, and without the run with that seed the two models differed by less than 0.1~cm.

The ten repeated runs did not confirm the gain. JEPA-24 has a mean error of 63.1~cm and Simple-24 of 62.2~cm. The difference is 0.9~cm in favour of Simple-24, with a 95\,\% interval from 3.6~cm in its favour to 1.9~cm in favour of JEPA-24 ($p=0.38$ over the runs). Simple-24 has the lower error at 16 of 21 sites and also a slightly higher steep IoU (80.3 against 79.9\,\%). None of the ten new runs of either model was as poor as the one with 82.0~cm. At the 12 sites, the same runs give 31.4~cm for both models. The full version does not differ clearly from the simple one either (61.5 and 62.2~cm, $p=0.34$ over the runs).

All three training objectives thus give nearly the same terrain error, and at the new sites the error of all three is 22 to 24~cm lower than that of ForPT. This does not prove that they are equal, because an effect of 1 to 3~cm could still be missed. The example also shows that a $p$-value over sites can be misleading when it rests on few fine-tuning runs: it does not include the variation between the runs.

\subsection{Further training of ForPT with its own method}
\label{sec:contforpt}
The control shows that further training on airborne data is enough for most of the gain. At the 12 sites and 4 points per square metre, continued ForPT has a mean steep RMSE of 33.8~cm, averaged over ten scoring passes. ForPT has 37.6~cm in the same test, Simple-24 32.2~cm and OROS-3D 31.8~cm. The gain of continued ForPT over ForPT is 3.8~cm (95\,\% interval 1.5 to 6.1~cm, corrected $p=0.032$).

Our method was not shown to be better than this control. Simple-24 is 1.6~cm better on average, but the interval reaches from $-0.5$ to 3.9~cm, and it has the lower error at only 7 of 12 sites ($p=0.30$). The result for OROS-3D is similar (2.0~cm, interval $-0.5$ to 5.2~cm, 9 of 12 sites, uncorrected $p=0.09$). By our plan, we therefore do not claim that our training method is better than that of ForPT. The test does not show that the two are equal either.

At the 21 new sites, continued ForPT reaches 66.1~cm, compared with 85.5~cm for ForPT and 61.5~cm for OROS-3D (Table~\ref{tab:newsites}). It thus obtains 19.4 of the 24.0~cm, or about 81\,\% of the gain. In this secondary comparison, our models have a lower error than the control, by 4.6~cm for OROS-3D (interval 0.6 to 10.2~cm, 15 of 21 sites) and 3.9~cm for Simple-24 (0.5 to 9.0~cm, 14 of 21 sites). The evidence is weak. If whole regions are resampled instead of sites, the intervals start at 0.1 and $-0.1$~cm. Most of the difference comes from a few difficult sites, and without the three largest differences 1.3~cm remain for OROS-3D. In the ten later fine-tuning runs at the 12 sites, the mean error of our models is also lower, by 3.1~cm for OROS-3D ($-0.1$ to 7.3~cm) and 3.4~cm for Simple-24 (0.9 to 6.8~cm). A small advantage in very sparse scans is therefore possible, but the main test did not confirm it.

In denser scans we found no advantage of our method. At 8 points per square metre, continued ForPT and OROS-3D have nearly the same error at the new sites (49.9 and 49.8~cm). At full density continued ForPT is better, with 26.5 against 29.1~cm (14 of 21 sites, $p=0.046$ over the sites).

The control also lost accuracy on dense forest scans. In the fixed-network test on FOR-instanceV2 it reaches 74.8\,\% mIoU, compared with 81.6\,\% for ForPT, 76.5\,\% for OROS-3D and 79.4\,\% for Simple-24. At 15 points per square metre it reaches 70.4\,\%, between ForPT (67.2\,\%) and OROS-3D (73.7\,\%). The loss on dense scans is thus not specific to our method.

\subsection{Repeated scoring}
\label{sec:repeat}
The networks process the points in a random order, so two passes of the same model over the same scan give slightly different results. Except for the main tests in Section~\ref{sec:contforpt}, the scores above come from one pass and one random thinning. To see how much this matters, we repeated the scoring with ten random point orders and, separately, with ten other random thinnings (Table~\ref{tab:repeat}). These repeats also followed a written plan. MALiBU3D has only two passes with other point orders, because we had wrongly assumed that its order is fixed. It has all ten thinnings.

\begin{table}[!htbp]
  \centering
  \caption{\textbf{Repeated scoring at 4 points per square metre with thinned fine-tuning (steep RMSE, cm).} The standard deviation is between passes. In the last column both the thinning and the point order change. In the comparisons, the first number is the gain of the first model, followed by the number of sites where it is better and the uncorrected Wilcoxon $p$.}
  \label{tab:repeat}
  \footnotesize
  \setlength{\tabcolsep}{4pt}
  \begin{tabular}{@{}lccc@{}}
    \toprule
    & \textbf{One pass (main text)} & \textbf{Ten point orders} & \textbf{Ten thinnings} \\
    \midrule
    Full-24 & 31.75 & 31.82{\scriptsize$\pm$0.53} & 31.30{\scriptsize$\pm$1.46} \\
    Simple-24 & 31.95 & 32.23{\scriptsize$\pm$0.64} & 31.63{\scriptsize$\pm$1.36} \\
    Full-8 & 32.43 & 32.08{\scriptsize$\pm$0.34} & 31.41{\scriptsize$\pm$1.90} \\
    Simple-8 & 31.62 & 32.16{\scriptsize$\pm$0.46} & 31.63{\scriptsize$\pm$1.88} \\
    ForPT & 36.51 & 37.56{\scriptsize$\pm$0.61} & 36.89{\scriptsize$\pm$1.54} \\
    MALiBU3D & 37.71 & 37.63{\scriptsize$\pm$0.44} (two passes) & 37.75{\scriptsize$\pm$0.94} \\
    \subrule
    Full-24 vs.\ ForPT & $+4.76$, 11/12, $p = 0.009$ & $+5.74$, 11/12, $p = 0.016$ & $+5.59$, 12/12, $p = 0.0005$ \\
    Full-24 vs.\ MALiBU3D & $+5.96$, 10/12, $p = 0.003$ & $+5.80$, 10/12, $p = 0.009$ & $+6.44$, 11/12, $p = 0.001$ \\
    Full-24 vs.\ Simple-24 & $+0.19$, 5/12, $p = 0.73$ & $+0.40$, 7/12, $p = 0.91$ & $+0.33$, 8/12, $p = 0.23$ \\
    \subrule
    Full-8 vs.\ ForPT & $+4.09$, 11/12, $p = 0.012$ & $+5.48$, 11/12, $p = 0.003$ & $+5.48$, 12/12, $p = 0.0005$ \\
    Full-8 vs.\ MALiBU3D & $+5.28$, 8/12, $p = 0.021$ & $+5.54$, 10/12, $p = 0.009$ & $+6.34$, 11/12, $p = 0.001$ \\
    Full-8 vs.\ Simple-8 & $-0.81$, 4/12, $p = 0.23$ & $+0.08$, 8/12, $p = 0.38$ & $+0.22$, 6/12, $p = 0.79$ \\
    \bottomrule
  \end{tabular}
\end{table}

The gain of OROS-3D over ForPT is 5.7~cm on average over the point orders and 5.6~cm over the thinnings. Both values are larger than the 4.8~cm of the single pass, in which ForPT happened to score well. The four main comparisons remain significant when corrected as a group of four ($p \le 0.019$ and $p = 0.002$). The four adapted models lie within 0.5~cm of each other in both averages, and the lead of Simple-8 over Full-8 disappears. Averaged over the point orders, the gain over ForPT at 8 points per square metre falls from 5.1 to 3.9~cm. At full density these averages confirm that OROS-3D is not better than ForPT (13.8 against 13.4~cm).

\subsection{Design tests on a smaller area}
\label{sec:ablation}
Before the full-scale runs, we tested parts of the design on 40~km$^2$ of ALS data. These runs guided our choices. Except where noted, each setting was pretrained once, so the results are indicative only.

\textbf{Density asymmetry.} The first test asks whether the teacher should see the dense scan. We compared runs in which only the student is thinned with runs in which both sides are thinned, for random and for survey-like thinning. A fixed-network test on the forest benchmark gave the scores in Table~\ref{tab:asym}. At 15 points per square metre, thinning only the student gave a higher mIoU than thinning both sides, by 10.2 percentage points for random and 8.3 for survey-like thinning. A second pretraining run of the random pair gave a similar difference of 10.1 points. Most of this difference arises because thinning both sides lowers the score well below ForPT. Relative to ForPT, thinning only the student changed the score by $+2.5$ and $-0.6$ points, which is less than the spread between runs. The design therefore avoids a loss more clearly than it produces a gain at this scale. On the dense scans the asymmetric runs score about 1~point lower than the symmetric ones.

\begin{table}[!htbp]
  \centering
  \caption{\textbf{Should the teacher see the dense scan?} Early tests on 40~km$^2$ with the prototype loss only. Values are mIoU (\%) on FOR-instanceV2 with a fixed network, as mean $\pm$ standard deviation of three runs of the final layer. Columns give the point density per square metre; ``wood'' is the IoU of wood alone, and ``shaded'' also imitates scan lines and canopy shading.}
  \label{tab:asym}
  \resizebox{\textwidth}{!}{%
  \begin{tabular}{@{}lcccccc@{}}
    \toprule
    \textbf{Model} & \textbf{Dense}\,$\uparrow$ & \textbf{50}\,$\uparrow$ & \textbf{30}\,$\uparrow$ & \textbf{15}\,$\uparrow$ & \textbf{15, wood}\,$\uparrow$ & \textbf{15, shaded}\,$\uparrow$ \\
    \midrule
    ForPT & 81.56{\scriptsize$\pm$0.41} & 78.42{\scriptsize$\pm$0.37} & 74.39{\scriptsize$\pm$1.54} & 67.18{\scriptsize$\pm$3.10} & 33.21{\scriptsize$\pm$3.80} & 67.80{\scriptsize$\pm$2.05} \\
    Both thinned, at random & \best{81.72}{\scriptsize$\pm$0.17} & 77.80{\scriptsize$\pm$0.53} & 72.14{\scriptsize$\pm$1.41} & 59.40{\scriptsize$\pm$2.90} & 22.31{\scriptsize$\pm$1.74} & 62.94{\scriptsize$\pm$2.35} \\
    Both thinned, survey-like & 81.33{\scriptsize$\pm$0.38} & 77.93{\scriptsize$\pm$0.36} & 72.39{\scriptsize$\pm$1.36} & 58.27{\scriptsize$\pm$3.41} & 22.41{\scriptsize$\pm$1.41} & 63.46{\scriptsize$\pm$2.57} \\
    \rowcolor{ethsage}
    \textbf{Only student thinned, survey-like} & 80.26{\scriptsize$\pm$0.24} & 78.87{\scriptsize$\pm$0.36} & 75.67{\scriptsize$\pm$1.23} & 66.59{\scriptsize$\pm$3.78} & 33.58{\scriptsize$\pm$3.02} & 69.60{\scriptsize$\pm$2.19} \\
    \rowcolor{ethsage}
    \textbf{Only student thinned, at random} & 80.67{\scriptsize$\pm$0.39} & \best{79.25}{\scriptsize$\pm$0.19} & \best{76.66}{\scriptsize$\pm$0.70} & \best{69.64}{\scriptsize$\pm$2.90} & \best{38.04}{\scriptsize$\pm$1.63} & \best{71.12}{\scriptsize$\pm$1.51} \\
    \bottomrule
  \end{tabular}}
\end{table}

\begin{figure}[!t]
  \centering
  \includegraphics[width=0.86\textwidth]{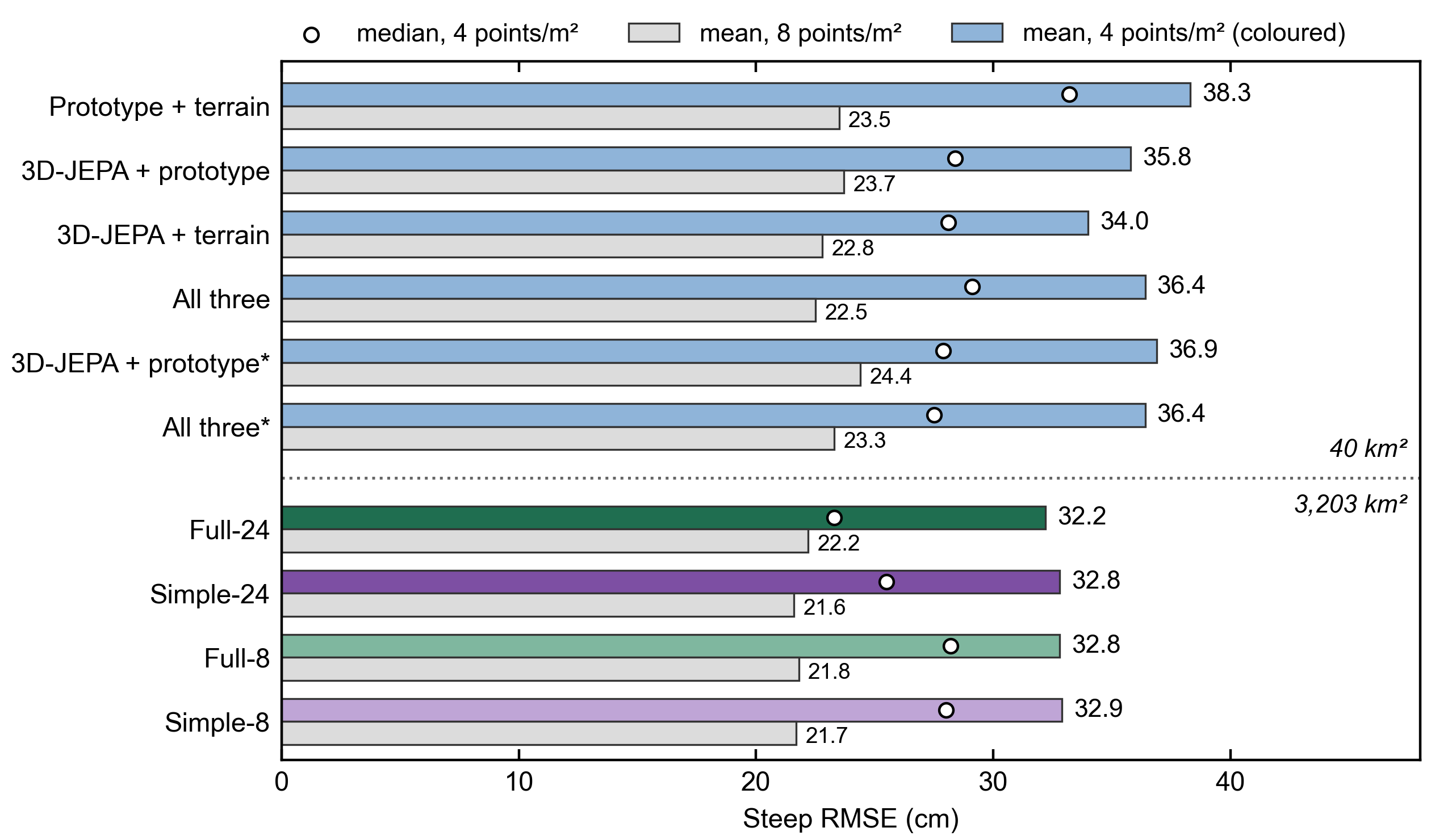}
  \caption{\textbf{Steep RMSE for different training objectives.} Top: early tests on 40~km$^2$, one run each; an asterisk marks runs with a prototype weight of 0.50 instead of 0.25. Bottom: the four full-scale models, means of three fine-tuning runs. All models had standard fine-tuning.}
  \label{fig:objectives}
\end{figure}

\textbf{Training objectives.} The second test varied the loss weights in six runs (Fig.~\ref{fig:objectives} and Table~\ref{tab:sweep}). Adding the 3D-JEPA loss to the other two lowered the mean steep RMSE at 4 points per square metre by 2.0~cm (from 38.3 to 36.4~cm) and the median by 4.2~cm. Removing the prototype loss gave the lowest error (34.0~cm), but it also lowered the forest score at 15 points per square metre by 4.9~points. The terrain loss had no clear effect: it lowered the error slightly at 8 points per square metre and gave mixed results at 4. We chose the combination of all three losses for the full version on this basis. As Sections~\ref{sec:control} and~\ref{sec:jepaalone} show, we found no clear benefit of the 3D-JEPA loss at full scale.

\begin{table}[!htbp]
  \centering
  \caption{\textbf{Early tests of the training objectives on 40~km$^2$ (one run each), with the full-scale models for comparison.} The full-scale rows are means of three runs. $\lambda_J$, $\lambda_P$ and $\lambda_G$ are the weights of the 3D-JEPA, prototype and terrain losses. All models had standard fine-tuning. The first two result columns are mIoU on FOR-instanceV2 with a fixed network (\%; wood in brackets). The others are for steep slopes at the 12 sites: steep IoU (\%) and steep RMSE (cm). ``Same'' is the RMSE against a reference thinned in the same way. The numbers 15, 8 and 4 in the headings are points per square metre. Bold results mark the best value among the six 40~km$^2$ rows and among the four full-scale rows.}
  \label{tab:sweep}
  \resizebox{\textwidth}{!}{%
  \begin{tabular}{@{}lccc@{\;\;}cc@{\;\;}ccc@{}}
    \toprule
    \textbf{Training losses} & $\lambda_J$ & $\lambda_P$ & $\lambda_G$ & \textbf{Forest, dense}\,$\uparrow$ & \textbf{Forest, 15 (wood)}\,$\uparrow$ & \textbf{8: RMSE (same)}\,$\downarrow$ & \textbf{4: steep IoU}\,$\uparrow$ & \textbf{4: RMSE (median / same)}\,$\downarrow$ \\
    \midrule
    3D-JEPA + terrain & 1.0 & 0.00 & 0.25 & 81.15 & 68.59 (31.04) & 22.8 (11.5) & \best{88.60} & \best{34.0} (28.1 / \best{14.6}) \\
    Prototype + terrain & 0.0 & 0.25 & 0.25 & 81.33 & \best{73.70} (\best{38.68}) & 23.5 (13.2) & 88.11 & 38.3 (33.2 / 17.5) \\
    3D-JEPA + prototype & 1.0 & 0.25 & 0.00 & 81.47 & 73.35 (37.87) & 23.7 (12.5) & 88.25 & 35.8 (28.4 / 16.0) \\
    \textbf{All three} & \textbf{1.0} & \textbf{0.25} & \textbf{0.25} & 81.35 & 73.49 (38.18) & \best{22.5} (\best{11.3}) & 88.34 & 36.4 (29.1 / 15.7) \\
    \subrule
    3D-JEPA + prototype (0.50) & 1.0 & 0.50 & 0.00 & \best{81.56} & 73.18 (37.76) & 24.4 (13.1) & 88.25 & 36.9 (27.9 / 18.1) \\
    All three, prototype (0.50) & 1.0 & 0.50 & 0.25 & 81.46 & 73.42 (38.17) & 23.3 (12.2) & 88.14 & 36.4 (\best{27.5} / 17.2) \\
    \subrule
    \rowcolor{ethsage}
    \textbf{Full-24, 3{,}203 km$^2$} & \textbf{1.0} & \textbf{0.25} & \textbf{0.25} & 76.51 & \best{73.66} (\best{39.01}) & 22.2 (11.3) & 89.19 & \best{32.2} (\best{23.3} / 13.0) \\
    \rowcolor{ethsage}
    \textbf{Simple-24, 3{,}203 km$^2$} & 0.0 & 0.25 & 0.00 & 79.38 & 72.53 (38.67) & \best{21.6} (\best{10.0}) & 89.23 & 32.8 (25.5 / \best{11.9}) \\
    Full-8, 3{,}203 km$^2$ & 1.0 & 0.25 & 0.25 & 79.56 & 66.79 (31.16) & 21.8 (10.6) & \best{89.33} & 32.8 (28.2 / 12.3) \\
    Simple-8, 3{,}203 km$^2$ & 0.0 & 0.25 & 0.00 & \best{80.11} & 65.22 (30.34) & 21.7 (10.7) & 89.31 & 32.9 (28.0 / 13.4) \\
    \bottomrule
  \end{tabular}}
\end{table}

\subsection{Forest benchmark}
\label{sec:forest}
\begin{figure}[!t]
  \centering
  \includegraphics[width=1\textwidth]{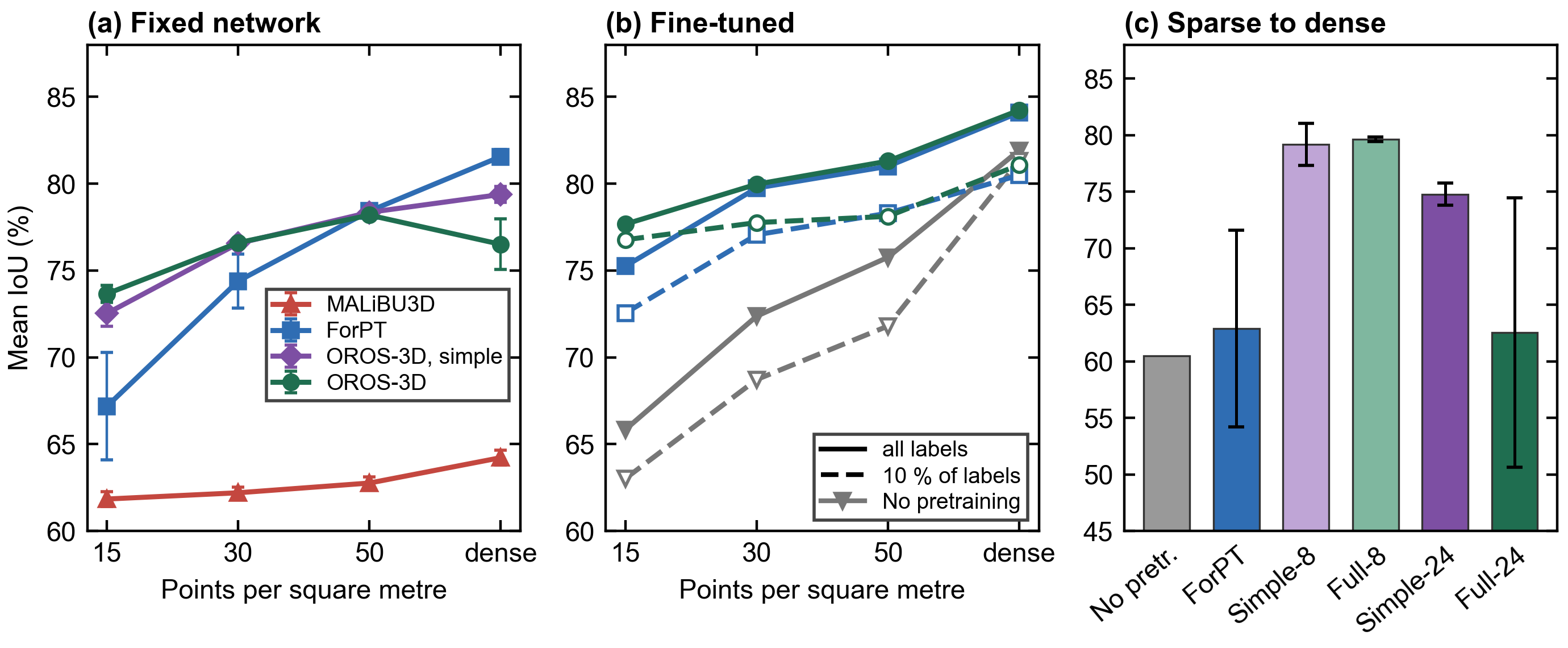}
  \caption{\textbf{Results on the forest benchmark.} (a) Fixed network. (b) Whole network fine-tuned on dense scans with all or 10\,\% of the labels; blue: ForPT, green: OROS-3D; single runs. (c) Fine-tuned on thinned scans with 10\,\% of the labels and applied to dense scans (Appendix~\ref{app:forest}). Error bars in (a) and (c) show the standard deviation of three runs; the network without pretraining was run once.}
  \label{fig:forest}
\end{figure}

Figure~\ref{fig:forest} and Table~\ref{tab:forest} show the results on FOR-instanceV2. In the fixed-network test (Fig.~\ref{fig:forest}a), OROS-3D scores higher than ForPT on scans thinned to 15 points per square metre (73.7 against 67.2\,\% mIoU) and lower on the dense scans (76.5 against 81.6\,\%). The adaptation thus shifts the network towards sparse data at the expense of dense data. Longer training strengthened this shift: the full version after 8 epochs reaches 79.6\,\% on the dense scans and 66.8\,\% at 15 points per square metre. JEPA-24 is close to the full version, with 76.3\,\% on the dense scans and 73.0\,\% at 15 points per square metre. ForPT and OROS-3D were tested with different random thinnings, and the scores of ForPT at 15 points per square metre have a standard deviation of 3.1~points between runs. MALiBU3D reaches 64.2\,\% on the dense scans in this test. It was not developed to separate wood from leaves, and its wood IoU at 15 points per square metre is only 4.2\,\%.

When the whole network is fine-tuned on all labels (Fig.~\ref{fig:forest}b), the loss on dense scans disappears (84.2\,\% for OROS-3D and 84.1\,\% for ForPT). At 15 points per square metre OROS-3D then scores 2.4~points higher than ForPT (77.7 against 75.3\,\%), and with only 10\,\% of the labels 4.2~points higher (76.8 against 72.6\,\%). The simple version gives nearly the same values. These are single runs, so we do not test them statistically.

\begin{table}[!htbp]
  \centering
  \caption{\textbf{Results on FOR-instanceV2.} Mean IoU of ground, wood and leaves (\%) by point density per square metre; ``wood'' is the IoU of wood alone, and ``shaded'' also imitates scan lines and canopy shading. Values with $\pm$ are means and standard deviations of three runs, the others are single runs. Bold marks the highest value in each group. Because single runs are compared with averages, small differences are not a ranking.}
  \label{tab:forest}
  \resizebox{\textwidth}{!}{%
  \begin{tabular}{@{}ll@{\;\;}cccccc@{}}
    \toprule
    \textbf{Training} & \textbf{Model} & \textbf{Dense}\,$\uparrow$ & \textbf{50}\,$\uparrow$ & \textbf{30}\,$\uparrow$ & \textbf{15}\,$\uparrow$ & \textbf{15, wood}\,$\uparrow$ & \textbf{15, shaded}\,$\uparrow$ \\
    \midrule
    \multirow{7}{*}{\textbf{All labels}}
      & No pretraining & 81.92 & 75.76 & 72.37 & 65.84 & 22.46 & 67.09 \\
      & ForPT & 84.10 & 81.00 & 79.75 & 75.25 & 40.64 & 72.37 \\
      & Early simple, 40 km$^2$ & \best{84.36} & 80.91 & 79.44 & 75.86 & 41.58 & 73.73 \\
      & \cellcolor{ethsage}\textbf{Simple-8} & \cellcolor{ethsage}84.13 & \cellcolor{ethsage}\best{81.43} & \cellcolor{ethsage}\best{80.28} & \cellcolor{ethsage}77.66 & \cellcolor{ethsage}44.76 & \cellcolor{ethsage}75.86 \\
      & \cellcolor{ethsage}\textbf{Full-8} & \cellcolor{ethsage}84.16 & \cellcolor{ethsage}81.38 & \cellcolor{ethsage}80.15 & \cellcolor{ethsage}\best{77.74} & \cellcolor{ethsage}\best{44.82} & \cellcolor{ethsage}75.92 \\
      & \cellcolor{ethsage}\textbf{Simple-24} & \cellcolor{ethsage}84.31 & \cellcolor{ethsage}81.22 & \cellcolor{ethsage}80.04 & \cellcolor{ethsage}77.71 & \cellcolor{ethsage}44.17 & \cellcolor{ethsage}\best{76.35} \\
      & \cellcolor{ethsage}\textbf{Full-24} & \cellcolor{ethsage}84.23 & \cellcolor{ethsage}81.30 & \cellcolor{ethsage}79.97 & \cellcolor{ethsage}77.67 & \cellcolor{ethsage}43.12 & \cellcolor{ethsage}75.73 \\
    \subrule
    \multirow{7}{*}{\textbf{10\% of labels}}
      & No pretraining & 81.31 & 71.80 & 68.72 & 63.02 & 19.12 & 63.43 \\
      & ForPT & 80.49 & 78.30 & 77.06 & 72.55 & 36.87 & 72.03 \\
      & Early simple, 40 km$^2$ & 80.69 & 78.31 & 76.90 & 72.12 & 35.43 & 71.62 \\
      & \cellcolor{ethsage}\textbf{Simple-8} & \cellcolor{ethsage}82.29 & \cellcolor{ethsage}78.41 & \cellcolor{ethsage}77.63 & \cellcolor{ethsage}74.17 & \cellcolor{ethsage}39.52 & \cellcolor{ethsage}73.13 \\
      & \cellcolor{ethsage}\textbf{Full-8} & \cellcolor{ethsage}\best{82.74} & \cellcolor{ethsage}\best{78.61} & \cellcolor{ethsage}\best{77.94} & \cellcolor{ethsage}76.38 & \cellcolor{ethsage}\best{43.07} & \cellcolor{ethsage}74.57 \\
      & \cellcolor{ethsage}\textbf{Simple-24} & \cellcolor{ethsage}81.20 & \cellcolor{ethsage}78.04 & \cellcolor{ethsage}77.58 & \cellcolor{ethsage}76.44 & \cellcolor{ethsage}42.53 & \cellcolor{ethsage}\best{74.80} \\
      & \cellcolor{ethsage}\textbf{Full-24} & \cellcolor{ethsage}81.08 & \cellcolor{ethsage}78.12 & \cellcolor{ethsage}77.76 & \cellcolor{ethsage}\best{76.77} & \cellcolor{ethsage}42.99 & \cellcolor{ethsage}74.74 \\
    \subrule
    \multirow{7}{*}{\shortstack[l]{\textbf{10\% of labels, thinned}\\{\scriptsize($12$--$28$ points/m$^2$)}}}
      & No pretraining (1) & 60.49 & 62.92 & 62.31 & 61.31 & 11.01 & 63.00 \\
      & ForPT (3) & 62.92{\scriptsize$\pm$8.69} & 78.02{\scriptsize$\pm$0.23} & 77.25{\scriptsize$\pm$0.27} & 75.67{\scriptsize$\pm$0.24} & 40.65{\scriptsize$\pm$0.70} & 74.37{\scriptsize$\pm$0.15} \\
      & Early simple, 40 km$^2$ (1) & 67.16 & 77.45 & 77.22 & 75.48 & 40.74 & 74.12 \\
      & \cellcolor{ethsage}\textbf{Simple-8 (3)} & \cellcolor{ethsage}79.20{\scriptsize$\pm$1.85} & \cellcolor{ethsage}78.10{\scriptsize$\pm$0.24} & \cellcolor{ethsage}77.52{\scriptsize$\pm$0.22} & \cellcolor{ethsage}76.01{\scriptsize$\pm$0.44} & \cellcolor{ethsage}42.10{\scriptsize$\pm$0.69} & \cellcolor{ethsage}74.97{\scriptsize$\pm$0.27} \\
      & \cellcolor{ethsage}\textbf{Full-8 (3)} & \cellcolor{ethsage}\best{79.64}{\scriptsize$\pm$0.22} & \cellcolor{ethsage}77.79{\scriptsize$\pm$0.22} & \cellcolor{ethsage}77.27{\scriptsize$\pm$0.13} & \cellcolor{ethsage}75.69{\scriptsize$\pm$0.32} & \cellcolor{ethsage}40.89{\scriptsize$\pm$1.07} & \cellcolor{ethsage}74.92{\scriptsize$\pm$0.16} \\
      & \cellcolor{ethsage}\textbf{Simple-24 (3)} & \cellcolor{ethsage}74.78{\scriptsize$\pm$0.98} & \cellcolor{ethsage}78.10{\scriptsize$\pm$0.45} & \cellcolor{ethsage}77.73{\scriptsize$\pm$0.53} & \cellcolor{ethsage}\best{76.71}{\scriptsize$\pm$0.22} & \cellcolor{ethsage}42.83{\scriptsize$\pm$1.17} & \cellcolor{ethsage}75.48{\scriptsize$\pm$0.30} \\
      & \cellcolor{ethsage}\textbf{Full-24 (3)} & \cellcolor{ethsage}62.56{\scriptsize$\pm$11.93} & \cellcolor{ethsage}\best{78.34}{\scriptsize$\pm$0.08} & \cellcolor{ethsage}\best{78.06}{\scriptsize$\pm$0.15} & \cellcolor{ethsage}76.65{\scriptsize$\pm$0.17} & \cellcolor{ethsage}\best{43.10}{\scriptsize$\pm$0.50} & \cellcolor{ethsage}\best{75.62}{\scriptsize$\pm$0.07} \\
    \subrule
    \multirow{8}{*}{\textbf{Fixed network}}
      & MALiBU3D (3) & 64.22{\scriptsize$\pm$0.43} & 62.76{\scriptsize$\pm$0.36} & 62.20{\scriptsize$\pm$0.33} & 61.84{\scriptsize$\pm$0.42} & 4.21{\scriptsize$\pm$0.88} & 63.31{\scriptsize$\pm$0.19} \\
      & ForPT (3) & \best{81.56}{\scriptsize$\pm$0.41} & 78.42{\scriptsize$\pm$0.37} & 74.39{\scriptsize$\pm$1.54} & 67.18{\scriptsize$\pm$3.10} & 33.21{\scriptsize$\pm$3.80} & 67.80{\scriptsize$\pm$2.05} \\
      & Early full, 40 km$^2$ (1) & 81.35 & \best{79.33} & \best{77.43} & 73.49 & 38.18 & --- \\
      & Full-8 after 4 epochs (1) & 79.33 & 78.78 & 76.42 & 71.87 & 35.50 & 72.66 \\
      & \cellcolor{ethsage}\textbf{Simple-8 (3)} & \cellcolor{ethsage}80.11{\scriptsize$\pm$0.61} & \cellcolor{ethsage}77.91{\scriptsize$\pm$0.46} & \cellcolor{ethsage}74.39{\scriptsize$\pm$0.25} & \cellcolor{ethsage}65.22{\scriptsize$\pm$1.35} & \cellcolor{ethsage}30.34{\scriptsize$\pm$0.31} & \cellcolor{ethsage}70.44{\scriptsize$\pm$0.40} \\
      & \cellcolor{ethsage}\textbf{Full-8 (3)} & \cellcolor{ethsage}79.56{\scriptsize$\pm$0.66} & \cellcolor{ethsage}78.22{\scriptsize$\pm$0.46} & \cellcolor{ethsage}74.96{\scriptsize$\pm$0.68} & \cellcolor{ethsage}66.79{\scriptsize$\pm$2.32} & \cellcolor{ethsage}31.16{\scriptsize$\pm$0.93} & \cellcolor{ethsage}71.25{\scriptsize$\pm$0.53} \\
      & \cellcolor{ethsage}\textbf{Simple-24 (3)} & \cellcolor{ethsage}79.38{\scriptsize$\pm$0.46} & \cellcolor{ethsage}78.35{\scriptsize$\pm$0.16} & \cellcolor{ethsage}76.56{\scriptsize$\pm$0.19} & \cellcolor{ethsage}72.53{\scriptsize$\pm$0.74} & \cellcolor{ethsage}38.67{\scriptsize$\pm$0.12} & \cellcolor{ethsage}73.41{\scriptsize$\pm$0.22} \\
      & \cellcolor{ethsage}\textbf{Full-24 (3)} & \cellcolor{ethsage}76.51{\scriptsize$\pm$1.45} & \cellcolor{ethsage}78.19{\scriptsize$\pm$0.23} & \cellcolor{ethsage}76.60{\scriptsize$\pm$0.17} & \cellcolor{ethsage}\best{73.66}{\scriptsize$\pm$0.49} & \cellcolor{ethsage}\best{39.01}{\scriptsize$\pm$0.14} & \cellcolor{ethsage}\best{73.76}{\scriptsize$\pm$0.15} \\
    \bottomrule
  \end{tabular}}
\end{table}

We also trained the models on sparse scans and applied them to dense ones. Here OROS-3D has no advantage over ForPT; Appendix~\ref{app:forest} gives the details.

\subsection{Computing cost}
\label{sec:cost}
At full density, OROS-3D processes 904,000 points per second on one RTX PRO 6000 Blackwell GPU, including data preparation but not the construction of the terrain model. MALiBU3D processes 405,000. The peak graphics memory is 1.15~GB for OROS-3D and 3.79~GB for MALiBU3D. OROS-3D is thus about twice as fast and needs less than a third of the memory (Fig.~\ref{fig:density}b). This advantage comes from the LitePT-S architecture, which OROS-3D shares with ForPT. The adaptation itself does not change the cost of using the network.

\section{Discussion}
\label{sec:discussion}
\subsection{Why the adaptation helps in sparse scans}
The results show a consistent pattern: the benefit of the adaptation is largest in sparse scans and at the most difficult sites. With thinned fine-tuning, the gain over ForPT at the new sites falls from 24.0~cm at 4 points per square metre to 9.1~cm at 8 and 2.8~cm at full density. At the first 12 sites it is also clear at 4 points per square metre, less certain at 8 with the original three runs and absent at full density. The same shift appears on the forest benchmark, where the unchanged adapted network gains accuracy at 15 points per square metre and loses it on dense scans.

Most of this gain does not depend on our training method. ForPT also improves when its own training simply continues on airborne data, although its views are not thinned. The type of data is therefore a likely main reason: the network sees many more scans taken from the air, over steep and forested terrain. We did not test which property of the data matters most.

Thinning only the student may add a smaller part in very sparse scans. There, a low shrub and a small rise in the ground can look alike, because only a few points describe each of them. The dense scan of the same place contains the missing information, and the student has to infer it from fewer points and wider surroundings. The advantage over continued ForPT appears only at 4 points per square metre, which fits this idea, but our main test did not confirm it. The error maps show what changes. The errors that OROS-3D avoids are mostly compact patches of vegetation that ForPT labels as ground, not small deviations over the whole slope.

Labels matter as well. Thinned fine-tuning alone removed 24 of the 60~cm of ForPT's error with standard fine-tuning. For a user who has labels, thinning the training scans is therefore the first and cheapest measure. The adaptation adds a further 4.8~cm at the 12 sites. It also makes the result less dependent on how the network is fine-tuned: with standard fine-tuning, or with only a new final layer, OROS-3D already reaches 32 to 33~cm.

\subsection{Choice of the training objective}
We had expected more from the 3D-JEPA and terrain losses. Prototypes describe each point by its membership in groups. We assumed that this could blur gradual properties such as slope, and that continuous targets would preserve them. The test on 40~km$^2$ seemed to support this view. At full scale, however, neither the two losses together nor the 3D-JEPA loss alone gave a clear gain after fine-tuning.

One possible explanation lies in the fixed teacher. The two main objectives copy the same network, which never changes: the prototype loss copies its groups, and the 3D-JEPA loss copies its features. In other joint-embedding methods the teacher follows the student and can improve during the training \citep{assran2023ijepa}. Here it cannot, so both losses may teach nearly the same lesson, namely to give the dense answer from sparse data. This lesson comes from the design of the views, which all versions share. A second possible explanation is that fine-tuning with labels evens out differences between the pretrained networks. In addition, little error is left that better labels could remove, about 13~cm at the new sites. We did not test these explanations. Our result therefore concerns 3D-JEPA with a fixed teacher and does not show that joint-embedding prediction is unsuitable for laser scans in general.

Two practical lessons follow. The simple version should be preferred for similar adaptations, because it has fewer parts and settings and we found no clear difference in accuracy after fine-tuning. In addition, a comparison of training objectives needs repeated runs. A difference between single runs on 40~km$^2$ and a difference of 7~cm from three fine-tuning runs both disappeared when we repeated the test on a larger scale or with more runs.

\subsection{Relation to earlier work}
Earlier work examined how point density, terrain and interpolation together determine the accuracy of a terrain model \citep{guo2010interpolation}. Our perfect-label RMSE quantifies the part of the error that comes from thinning and interpolation at our sites. At 4 points per square metre, 25.5 of the 31.8~cm would remain at the 12 sites without any labelling error, and 48.3 of the 61.5~cm at the new sites. Further progress in ground filtering can therefore reduce the error by about 6 and 13~cm on average at this density. A larger improvement would need better interpolation between ground points or denser surveys.

The classical filter shows how uneven a rule-based method with fixed settings can be: it fails at a few sites, yet in Saxony it has a lower error than ForPT and MALiBU3D and a similar error to OROS-3D. For pretrained networks, our results support the observation of the authors of ForPT that point density limits their use \citep{yue2026forpt}. They also show that this limit can be moved with unlabelled data, at the price of some accuracy on dense scans.

\subsection{Practical use}
Three recommendations follow for users of pretrained point-cloud networks. For steep terrain with 4 to 8 points per square metre, a network that was further trained on airborne data is the better starting point. Continuing the original training is a simple way to obtain one and gives most of the gain. For dense surveys the advantage of OROS-3D over ForPT is small and was visible only at the new sites, where MALiBU3D and continued ForPT had lower mean errors than OROS-3D. For dense forest scans on which the pretrained network is used without further training, the original ForPT is the better choice. In all cases, fine-tuning should include thinned scans when the target survey is sparser than the training data.

\subsection{Limitations}
\label{sec:limits}
\textbf{Method and data.} The control separates the effects of method and data only in part. It compares the two training methods as a whole and cannot show which setting matters. It is one training run with the published settings of ForPT, except for a smaller batch and our window size, and other settings might give a stronger control. With 12 sites, a difference of 1 to 4~cm in either direction could be missed.

\textbf{Strength of the evidence.} The number of sites is small, and we had already looked at the 12 sites while choosing settings on the smaller area. They are new places for the network but not an untouched final test. The 21 new sites were drawn later and do not have this weakness, but they all lie in one country and one survey. We had also made the same 15 comparisons before with the 8-epoch model. If both sets are counted together, the four main results are no longer significant at the 5\,\% level ($p = 0.062$ to $0.083$). Each full-scale model was pretrained only once, so the variation between pretraining runs is unknown. The ten repeated runs concern only the fine-tuning.

\textbf{Simulated sparsity.} We thinned modern dense surveys at random. Real sparse surveys have other scan patterns, and their pulses pass through the canopy differently. A test on real sparse surveys is still needed.

\textbf{Reference heights.} The reference comes from the ground labels of the mapping agencies, not from independent field measurements. In addition, the steep cells were selected with a slope calculated from the lowest points in 2~m cells, a calculation that the terrain loss also uses. This could favour the full version. The simple version never uses this calculation and reaches a similar error.

\textbf{Regions.} The adaptation data come from three European countries, and 90\,\% of the tested steep cells of the 12 sites and all those of the new sites lie in Swiss, Slovenian or French surveys. The results for other regions rest on four sites, three of which have little steep ground. Mountain ranges with other vegetation, such as tropical or boreal forest, were not tested.

\textbf{Other methods.} We tested one classical filter with one setting for all sites. Cloth simulation, filters based on triangulated networks, more labels for ForPT or a separate tuning of MALiBU3D could narrow the gap.

\section{Conclusion}
\label{sec:conclusion}
We presented OROS-3D, a method that adapts a pretrained forest network to sparse airborne laser scans without manual labels. A fixed teacher sees the dense scan, and a student learns to give the same output from a thinned and partly hidden version of it. We adapted ForPT on 3,203~km$^2$ of open data and evaluated the terrain models against a fixed reference, at 12 sites from surveys of six countries and at 21 new sites in the French Alps and Corsica.

At 4 points per square metre, the adaptation lowered the mean height error on steep slopes from 36.5 to 31.8~cm at the 12 sites (three runs), where perfect labels would give 25.5~cm. At the new sites, it lowered the error from 85.5 to 61.5~cm, where perfect labels would give 48.3~cm. The gain became smaller with increasing point density, and without fine-tuning the adapted network was less accurate than ForPT on dense forest scans.

Most of this gain comes from further training on airborne data. When ForPT was continued with its own method on the same data, its error fell to 66.1~cm at the new sites. At the 12 sites, our method was not shown to be better than this control. An additional advantage of 4 to 5~cm at the new sites appeared only in the sparsest scans and needs an independent test.

A single prototype loss was sufficient. The 3D-JEPA loss gave no demonstrated benefit over it, neither together with a terrain loss nor alone. An apparent gain of 7~cm with three fine-tuning runs did not return in ten further runs. For the full and the simple version, training three times longer changed the error at 4 points per square metre by less than 1~cm at the 12 sites.

Two tests should come next. Repeating the adaptation and the control with other random seeds would show how much the results vary between training runs, and whether our method adds anything in very sparse scans. An evaluation on real sparse surveys with independent height measurements would show how far the results apply outside our simulation.

\section*{Data and code availability}
The airborne laser data are open and available from the national and regional agencies named in the Acknowledgments. FOR-instanceV2 is described by \citet{xiang2025forestformer3d}. The model weights, the code and an interactive 3D viewer will be released with the published paper. In the released files, the full and the simple version are called OROS-JEPA and OROS-Proto. The name OROS-JEPA stands for the full version with all three losses, not for the JEPA-only version.

\section*{Use of Generative AI}
Generative AI coding and writing assistants were used during software engineering, language editing, and internal numerical/consistency verification. The authors designed the study, verified all experimental outputs and statistical analyses, reviewed every part of the manuscript, and take full responsibility for its contents.

\section*{Funding}
This research has been supported by the Italian Ministry of University and Research (MUR) through the \textbf{NATURA} project, funded under the FIS3 (\emph{Fondo Italiano per la Scienza}) Starting Grant programme (grant no.~\texttt{FIS-2024-07495}) at the National Institute of Oceanography and Applied Geophysics (OGS). The funder had no role in the study design, in the collection, analysis and interpretation of data, in the writing of the report, or in the decision to submit the article for publication.

\section*{Acknowledgments}
Computational experiments were performed on the University of Padova (UniPD) HPC cluster (RTX PRO 6000 Blackwell nodes). We gratefully acknowledge open national and regional airborne LiDAR archives from swisstopo (\texttt{swissSURFACE3D}), IGN France (\texttt{LiDAR HD}), the Surveying and Mapping Authority of the Republic of Slovenia (GURS), GeoBasis NRW, GeoSN Saxony, Polish GUGiK, and OpenTopography / LINZ New Zealand.

\FloatBarrier
\bibliographystyle{plainnat}
\bibliography{references}

\begin{thebibliography}{35}
\providecommand{\natexlab}[1]{#1}
\providecommand{\url}[1]{\texttt{#1}}
\expandafter\ifx\csname urlstyle\endcsname\relax
  \providecommand{\doi}[1]{doi: #1}\else
  \providecommand{\doi}{doi: \begingroup \urlstyle{rm}\Url}\fi

\bibitem[Assran et~al.(2023)Assran, Duval, Misra, Bojanowski, Vincent, Rabbat,
  LeCun, and Ballas]{assran2023ijepa}
Mahmoud Assran, Quentin Duval, Ishan Misra, Piotr Bojanowski, Pascal Vincent,
  Michael Rabbat, Yann LeCun, and Nicolas Ballas.
\newblock Self-supervised learning from images with a joint-embedding
  predictive architecture.
\newblock In \emph{Proceedings of the IEEE/CVF Conference on Computer Vision
  and Pattern Recognition (CVPR)}, pages 15619--15629, 2023.

\bibitem[Axelsson(2000)]{axelsson2000tin}
Peter Axelsson.
\newblock {DEM} generation from laser scanner data using adaptive {TIN} models.
\newblock In \emph{International Archives of Photogrammetry and Remote Sensing
  (IAPRS)}, volume XXXIII, Part B4, pages 110--117, 2000.

\bibitem[Caron et~al.(2020)Caron, Misra, Mairal, Goyal, Bojanowski, and
  Joulin]{caron2020swav}
Mathilde Caron, Ishan Misra, Julien Mairal, Priya Goyal, Piotr Bojanowski, and
  Armand Joulin.
\newblock Unsupervised learning of visual features by contrasting cluster
  assignments.
\newblock In \emph{Advances in Neural Information Processing Systems
  (NeurIPS)}, volume~33, pages 9912--9924, 2020.

\bibitem[Caron et~al.(2021)Caron, Touvron, Misra, J{\'e}gou, Mairal,
  Bojanowski, and Joulin]{caron2021dino}
Mathilde Caron, Hugo Touvron, Ishan Misra, Herv{\'e} J{\'e}gou, Julien Mairal,
  Piotr Bojanowski, and Armand Joulin.
\newblock Emerging properties in self-supervised vision transformers.
\newblock In \emph{IEEE/CVF International Conference on Computer Vision
  (ICCV)}, pages 9630--9640, 2021.
\newblock \doi{10.1109/ICCV48922.2021.00951}.

\bibitem[Choy et~al.(2019)Choy, Gwak, and Savarese]{choy2019minkowski}
Christopher Choy, JunYoung Gwak, and Silvio Savarese.
\newblock {4D} spatio-temporal {ConvNets}: {Minkowski} convolutional neural
  networks.
\newblock In \emph{IEEE/CVF Conference on Computer Vision and Pattern
  Recognition (CVPR)}, pages 3070--3079, 2019.
\newblock \doi{10.1109/CVPR.2019.00319}.

\bibitem[Geist et~al.(2026)Geist, Vincent, Chebbi, Garioud, Gonthier, Giordano,
  David, Wegner, Landrieu, and Robert]{geist2026malibu3d}
Louis Geist, Elliot Vincent, Mohamed~Ali Chebbi, Anatol Garioud, Nicolas
  Gonthier, S{\'e}bastien Giordano, Nicolas David, Jan~Dirk Wegner, Loic
  Landrieu, and Damien Robert.
\newblock {MALiBU3D}: A multitask aerial {LiDAR} benchmark for large-scale {3D}
  scene understanding.
\newblock \emph{arXiv preprint arXiv:2612.18889}, 2026.

\bibitem[Guo et~al.(2010)Guo, Li, Yu, and Alvarez]{guo2010interpolation}
Qinghua Guo, Wenkai Li, Hong Yu, and Otto Alvarez.
\newblock Effects of topographic variability and lidar sampling density on
  several {DEM} interpolation methods.
\newblock \emph{Photogrammetric Engineering \& Remote Sensing}, 76\penalty0
  (6):\penalty0 701--712, 2010.
\newblock \doi{10.14358/PERS.76.6.701}.

\bibitem[Hodges and Lehmann(1963)]{hodges1963estimates}
J.~L. Hodges and E.~L. Lehmann.
\newblock Estimates of location based on rank tests.
\newblock \emph{The Annals of Mathematical Statistics}, 34\penalty0
  (2):\penalty0 598--611, 1963.
\newblock \doi{10.1214/aoms/1177704172}.

\bibitem[Hodgson and Bresnahan(2004)]{hodgson2004accuracy}
Michael~E. Hodgson and Patrick Bresnahan.
\newblock Accuracy of airborne lidar-derived elevation: Empirical assessment
  and error budget.
\newblock \emph{Photogrammetric Engineering \& Remote Sensing}, 70\penalty0
  (3):\penalty0 331--339, 2004.
\newblock \doi{10.14358/PERS.70.3.331}.

\bibitem[Holm(1979)]{holm1979simple}
Sture Holm.
\newblock A simple sequentially rejective multiple test procedure.
\newblock \emph{Scandinavian Journal of Statistics}, 6\penalty0 (2):\penalty0
  65--70, 1979.

\bibitem[Hu et~al.(2024)Hu, Cheng, Xie, Li, and Zhu]{hu20243djepa}
Naiwen Hu, Haozhe Cheng, Yifan Xie, Shiqi Li, and Jihua Zhu.
\newblock {3D-JEPA}: A joint embedding predictive architecture for {3D}
  self-supervised representation learning.
\newblock \emph{arXiv preprint arXiv:2409.15803}, 2024.

\bibitem[Hu and Yuan(2016)]{hu2016deep}
Xiangyun Hu and Yi~Yuan.
\newblock Deep-learning-based classification for {DTM} extraction from {ALS}
  point cloud.
\newblock \emph{Remote Sensing}, 8\penalty0 (9):\penalty0 730, 2016.
\newblock \doi{10.3390/rs8090730}.

\bibitem[Jaboyedoff et~al.(2012)Jaboyedoff, Oppikofer, Abell{\'a}n, Derron,
  Loye, Metzger, and Pedrazzini]{jaboyedoff2012lidar}
Michel Jaboyedoff, Thierry Oppikofer, Antonio Abell{\'a}n, Marc-Henri Derron,
  Alex Loye, Richard Metzger, and Andrea Pedrazzini.
\newblock Use of {LIDAR} in landslide investigations: a review.
\newblock \emph{Natural Hazards}, 61\penalty0 (1):\penalty0 5--28, 2012.
\newblock \doi{10.1007/s11069-010-9634-2}.

\bibitem[Meng et~al.(2010)Meng, Currit, and Zhao]{meng2010ground}
Xuelian Meng, Nate Currit, and Kaiguang Zhao.
\newblock Ground filtering algorithms for airborne {LiDAR} data: A review of
  critical issues.
\newblock \emph{Remote Sensing}, 2\penalty0 (3):\penalty0 833--860, 2010.
\newblock \doi{10.3390/rs2030833}.

\bibitem[Oquab et~al.(2024)Oquab, Darcet, Moutakanni, Vo, Szafraniec, Khalidov,
  Fernandez, Haziza, Massa, El-Nouby, Assran, Ballas, Galuba, Howes, Huang, Li,
  Misra, Rabbat, Sharma, Synnaeve, Xu, J{\'e}gou, Mairal, Labatut, Joulin, and
  Bojanowski]{oquab2024dinov2}
Maxime Oquab, Timoth{\'e}e Darcet, Th{\'e}o Moutakanni, Huy~V. Vo, Marc
  Szafraniec, Vasil Khalidov, Pierre Fernandez, Daniel Haziza, Francisco Massa,
  Alaaeldin El-Nouby, Mahmoud Assran, Nicolas Ballas, Wojciech Galuba, Russell
  Howes, Po-Yao Huang, Shang-Wen Li, Ishan Misra, Michael Rabbat, Vasu Sharma,
  Gabriel Synnaeve, Hu~Xu, Herv{\'e} J{\'e}gou, Julien Mairal, Patrick Labatut,
  Armand Joulin, and Piotr Bojanowski.
\newblock {DINOv2}: Learning robust visual features without supervision.
\newblock \emph{Transactions on Machine Learning Research (TMLR)}, 2024.
\newblock arXiv:2304.07193.

\bibitem[Pang et~al.(2022)Pang, Wang, Tay, Liu, Tian, and
  Yuan]{pang2022pointmae}
Yatian Pang, Wenxiao Wang, Francis E.~H. Tay, Wei Liu, Yonghong Tian, and
  Li~Yuan.
\newblock Masked autoencoders for point cloud self-supervised learning.
\newblock \emph{arXiv preprint arXiv:2203.06604}, 2022.

\bibitem[Puliti et~al.(2023)Puliti, Pearse, Surov{\'y}, Wallace, Hollaus,
  Wielgosz, and Astrup]{puliti2023forinstance}
Stefano Puliti, Grant~D. Pearse, Peter Surov{\'y}, Luke Wallace, Markus
  Hollaus, Maciej Wielgosz, and Rasmus Astrup.
\newblock {FOR-instance}: a {UAV} laser scanning benchmark dataset for semantic
  and instance segmentation of individual trees.
\newblock \emph{arXiv preprint arXiv:2309.01279}, 2023.

\bibitem[Qi et~al.(2017)Qi, Yi, Su, and Guibas]{qi2017pointnetpp}
Charles~R. Qi, Li~Yi, Hao Su, and Leonidas~J. Guibas.
\newblock {PointNet++}: Deep hierarchical feature learning on point sets in a
  metric space.
\newblock \emph{arXiv preprint arXiv:1706.02413}, 2017.

\bibitem[Qin et~al.(2021)Qin, Tan, Ma, Zhang, and Li]{qin2021opengf}
Nannan Qin, Weikai Tan, Lingfei Ma, Dedong Zhang, and Jonathan Li.
\newblock {OpenGF}: An ultra-large-scale ground filtering dataset built upon
  open {ALS} point clouds around the world.
\newblock In \emph{IEEE/CVF Conference on Computer Vision and Pattern
  Recognition Workshops (CVPRW)}, pages 1082--1091, 2021.
\newblock \doi{10.1109/CVPRW53098.2021.00119}.

\bibitem[Reutebuch et~al.(2003)Reutebuch, McGaughey, Andersen, and
  Carson]{reutebuch2003accuracy}
Stephen~E. Reutebuch, Robert~J. McGaughey, Hans-Erik Andersen, and Ward~W.
  Carson.
\newblock Accuracy of a high-resolution lidar terrain model under a conifer
  forest canopy.
\newblock \emph{Canadian Journal of Remote Sensing}, 29\penalty0 (5):\penalty0
  527--535, 2003.
\newblock \doi{10.5589/m03-022}.

\bibitem[Saito et~al.(2024)Saito, Kudeshia, and
  Poovvancheri]{saito2024pointjepa}
Ayumu Saito, Prachi Kudeshia, and Jiju Poovvancheri.
\newblock {Point-JEPA}: A joint embedding predictive architecture for
  self-supervised learning on point cloud.
\newblock \emph{arXiv preprint arXiv:2404.16432}, 2024.

\bibitem[Sithole and Vosselman(2004)]{sithole2004filters}
George Sithole and George Vosselman.
\newblock Experimental comparison of filter algorithms for bare-{Earth}
  extraction from airborne laser scanning point clouds.
\newblock \emph{ISPRS Journal of Photogrammetry and Remote Sensing},
  59\penalty0 (1--2):\penalty0 85--101, 2004.
\newblock \doi{10.1016/j.isprsjprs.2004.05.004}.

\bibitem[Tarolli(2014)]{tarolli2014topography}
Paolo Tarolli.
\newblock High-resolution topography for understanding {Earth} surface
  processes: Opportunities and challenges.
\newblock \emph{Geomorphology}, 216:\penalty0 295--312, 2014.
\newblock \doi{10.1016/j.geomorph.2014.03.008}.

\bibitem[Thomas et~al.(2019)Thomas, Qi, Deschaud, Marcotegui, Goulette, and
  Guibas]{thomas2019kpconv}
Hugues Thomas, Charles~R. Qi, Jean-Emmanuel Deschaud, Beatriz Marcotegui,
  Fran{\c{c}}ois Goulette, and Leonidas Guibas.
\newblock {KPConv}: Flexible and deformable convolution for point clouds.
\newblock In \emph{IEEE/CVF International Conference on Computer Vision
  (ICCV)}, pages 6410--6419, 2019.
\newblock \doi{10.1109/ICCV.2019.00651}.

\bibitem[{Van Den Eeckhaut} et~al.(2007){Van Den Eeckhaut}, Poesen,
  Verstraeten, Vanacker, Nyssen, Moeyersons, {van Beek}, and
  Vandekerckhove]{vandeneeckhaut2007lidar}
M.~{Van Den Eeckhaut}, J.~Poesen, G.~Verstraeten, V.~Vanacker, J.~Nyssen,
  J.~Moeyersons, L.~P.~H. {van Beek}, and L.~Vandekerckhove.
\newblock Use of {LIDAR}-derived images for mapping old landslides under
  forest.
\newblock \emph{Earth Surface Processes and Landforms}, 32\penalty0
  (5):\penalty0 754--769, 2007.
\newblock \doi{10.1002/esp.1417}.

\bibitem[Wilcoxon(1945)]{wilcoxon1945individual}
Frank Wilcoxon.
\newblock Individual comparisons by ranking methods.
\newblock \emph{Biometrics Bulletin}, 1\penalty0 (6):\penalty0 80--83, 1945.
\newblock \doi{10.2307/3001968}.

\bibitem[Wu et~al.(2024)Wu, Jiang, Wang, Liu, Liu, Qiao, Ouyang, He, and
  Zhao]{wu2024ptv3}
Xiaoyang Wu, Li~Jiang, Peng-Shuai Wang, Zhijian Liu, Xihui Liu, Yu~Qiao, Wanli
  Ouyang, Tong He, and Hengshuang Zhao.
\newblock Point transformer {V3}: Simpler, faster, stronger.
\newblock In \emph{Proceedings of the IEEE/CVF Conference on Computer Vision
  and Pattern Recognition (CVPR)}, 2024.
\newblock arXiv:2312.10035.

\bibitem[Wu et~al.(2025)Wu, DeTone, Frost, Shen, Xie, Yang, Engel, Newcombe,
  Zhao, and Straub]{wu2025sonata}
Xiaoyang Wu, Daniel DeTone, Duncan Frost, Tianwei Shen, Chris Xie, Nan Yang,
  Jakob Engel, Richard Newcombe, Hengshuang Zhao, and Julian Straub.
\newblock Sonata: Self-supervised learning of reliable point representations.
\newblock In \emph{Proceedings of the IEEE/CVF Conference on Computer Vision
  and Pattern Recognition (CVPR)}, 2025.
\newblock arXiv:2503.16429.

\bibitem[Xiang et~al.(2025)Xiang, Wielgosz, Puliti, Kr{\'a}l,
  Kr{\r{u}}{\v{c}}ek, Missarov, and Astrup]{xiang2025forestformer3d}
Binbin Xiang, Maciej Wielgosz, Stefano Puliti, Kamil Kr{\'a}l, Martin
  Kr{\r{u}}{\v{c}}ek, Azim Missarov, and Rasmus Astrup.
\newblock {ForestFormer3D}: A unified framework for end-to-end segmentation of
  forest {LiDAR} {3D} point clouds.
\newblock \emph{arXiv preprint arXiv:2506.16991}, 2025.

\bibitem[Xie et~al.(2020)Xie, Gu, Guo, Qi, Guibas, and
  Litany]{xie2020pointcontrast}
Saining Xie, Jiatao Gu, Demi Guo, Charles~R. Qi, Leonidas Guibas, and
  Or~Litany.
\newblock {PointContrast}: Unsupervised pre-training for {3D} point cloud
  understanding.
\newblock In \emph{European Conference on Computer Vision (ECCV)}, pages
  574--591, 2020.
\newblock \doi{10.1007/978-3-030-58580-8_34}.

\bibitem[Yue et~al.(2026{\natexlab{a}})Yue, Puliti, Robert, Topalo{\u{g}}lu,
  Xiang, Wielgosz, Wegner, Astrup, Rupprecht, and Schindler]{yue2026forpt}
Yuanwen Yue, Stefano Puliti, Damien Robert, Atakan Topalo{\u{g}}lu, Binbin
  Xiang, Maciej Wielgosz, Jan~Dirk Wegner, Rasmus Astrup, Christian Rupprecht,
  and Konrad Schindler.
\newblock Toward a foundation model for forest point clouds.
\newblock \emph{arXiv preprint arXiv:2609.24787}, 2026{\natexlab{a}}.

\bibitem[Yue et~al.(2026{\natexlab{b}})Yue, Robert, Wang, Hong, Wegner,
  Rupprecht, and Schindler]{yue2026litept}
Yuanwen Yue, Damien Robert, Jianyuan Wang, Sunghwan Hong, Jan~Dirk Wegner,
  Christian Rupprecht, and Konrad Schindler.
\newblock {LitePT}: Lighter yet stronger point transformer.
\newblock In \emph{Proceedings of the IEEE/CVF Conference on Computer Vision
  and Pattern Recognition (CVPR)}, 2026{\natexlab{b}}.
\newblock arXiv:2512.13689.

\bibitem[Zhang et~al.(2003)Zhang, Chen, Whitman, Shyu, Yan, and
  Zhang]{zhang2003pmf}
Keqi Zhang, Shu-Ching Chen, Dean Whitman, Mei-Ling Shyu, Jianhua Yan, and
  Chengcui Zhang.
\newblock A progressive morphological filter for removing nonground
  measurements from airborne {LIDAR} data.
\newblock \emph{IEEE Transactions on Geoscience and Remote Sensing},
  41\penalty0 (4):\penalty0 872--882, 2003.
\newblock \doi{10.1109/TGRS.2003.810682}.

\bibitem[Zhang et~al.(2016)Zhang, Qi, Wan, Wang, Xie, Wang, and
  Yan]{zhang2016csf}
Wuming Zhang, Jianbo Qi, Peng Wan, Hongtao Wang, Donghui Xie, Xiaoyan Wang, and
  Guangjian Yan.
\newblock An easy-to-use airborne {LiDAR} data filtering method based on cloth
  simulation.
\newblock \emph{Remote Sensing}, 8\penalty0 (6):\penalty0 501, 2016.
\newblock \doi{10.3390/rs8060501}.

\bibitem[Zhao et~al.(2016)Zhao, Guo, Su, and Xue]{zhao2016ptd}
Xiaoqian Zhao, Qinghua Guo, Yanjun Su, and Baolin Xue.
\newblock Improved progressive {TIN} densification filtering algorithm for
  airborne {LiDAR} data in forested areas.
\newblock \emph{ISPRS Journal of Photogrammetry and Remote Sensing},
  117:\penalty0 79--91, 2016.
\newblock \doi{10.1016/j.isprsjprs.2016.03.016}.

\end{thebibliography}

\clearpage
\appendix
\setcounter{table}{0}\renewcommand{\thetable}{A\arabic{table}}
\setcounter{figure}{0}\renewcommand{\thefigure}{A\arabic{figure}}
\section{Further details of the adaptation}
\label{app:method}
\textbf{Views.} Blocks with more than 55,000 points are first cut to 44~$\times$~44~m, and the window of 28~$\times$~28~m is taken from this part. All views are resampled to the 5~cm grid. In thinned views, the weight of a point varies as a cosine across the scan lines, from 1 on a line to 0.20 midway between two lines, and the direction of the lines is random. Where the canopy is taller than 5~m, shading applies to points between 5 and 65\,\% of the height of the vegetation in a 2~m cell. A thinned view keeps at least 1,024 points (large views) or 512 points (small views). Small views at the strongest level can therefore be denser than the level implies.

\textbf{Training.} The runs used 16-bit floating-point numbers (bfloat16) and stored coordinates with a resolution of 1~cm. In the 8-epoch full run, 13 of the 40,040 steps were skipped because of numerical overflow. The gradient is shortened whenever its length exceeds a fixed limit, and this length depends on the sum of all losses. The effective step can therefore differ slightly between the full and the simple version. Only the final state of each of our 24-epoch runs was evaluated.

\textbf{Area seen during training.} One window covers 7.84\,\% of a block. If windows fall at random, 8 epochs cover about 48\,\% of the area and 24 epochs about 86\,\%. These are upper estimates, because even the large views contain only 40--100\,\% of the points of their window.

\textbf{Difference from the original ForPT training.} The simple version uses the same type of loss as ForPT. ForPT, however, was trained with a teacher that follows the student and with views that are not thinned.

\textbf{Tests on 40~km$^2$.} The runs of Table~\ref{tab:sweep} used 6 epochs. The data of both early tests came within about 2~km of the Swiss test sites. In the runs of Table~\ref{tab:asym}, the weights of the teacher were locked, but its normalization layers still followed each batch. The runs of Table~\ref{tab:sweep} and the full-scale runs also fixed the normalization.

\section{Plans fixed in advance}
\label{app:scoring}
Before the 8-epoch run of the simple version was submitted, we wrote down its analysis and stored checksums of the files. At that time we already knew the result of the full version with 8 epochs. If the main test was not significant, the plan credited the gain over ForPT to what both versions share, which includes the additional data, but only if the simple version had a lower error than ForPT, with a positive HL estimate and a 95\,\% bootstrap interval above zero. Both conditions are met: the HL estimates are 3.3~cm for the simple version after 8 and after 24 epochs, and Section~\ref{sec:control} gives the intervals.

The plan for the 24-epoch pair was fixed before these runs were submitted. It also stated that we would train longer only if a model improved by at least 2~cm from 8 to 24 epochs. Neither model did, so we stopped at 24 epochs.

The plan for JEPA-24 and the new sites was written before JEPA-24 was trained and before any model was scored at the new sites. It was made after we knew that the full version had shown no clear benefit. It called JEPA-24 better than Simple-24 if it was not worse by the rule below, the Wilcoxon test over the sites gave $p<0.05$, the HL estimate was positive and the mean difference stayed positive without any single site. It called JEPA-24 not worse if the lower end of the bootstrap interval lay above $-1.5$~cm. The first result met the conditions for ``better''.

The plan for the ten repeated runs was written after this result was known, because the difference came from one run. It used only the new runs and required an interval above zero and $p<0.05$ in the Mann--Whitney test. Neither condition was met, and the lower end of the interval ($-3.6$~cm) lies below $-1.5$~cm. By this rule a benefit of 3D-JEPA was not shown. No run was left out or replaced. The plan also asked for all 13 runs together, the old three and the new ten. They give 62.7~cm for JEPA-24, 63.6~cm for Simple-24, 61.6~cm for Full-24 and 85.3~cm for ForPT, and JEPA-24 is again not clearly better than Simple-24 (0.9~cm, interval $-2.4$ to 5.3~cm). One of the 13 runs of Simple-24 was more than 10~cm above the median of our models, and none of JEPA-24 (Fisher's exact test, $p=1.0$).

The plan for continued ForPT was fixed with checksums before its training. It also listed checks that could only remove a claim for our method, and these did not change the reading. The plan for continued ForPT at the new sites was written after the scores of the other models there were known, but before any score of the control existed. Ten other thinnings gave a difference of 2.4~cm between Simple-24 and continued ForPT ($p=0.08$), and the weights of the control's moving teacher gave 1.2~cm ($p=0.73$). After 8 instead of 24 epochs, the control had an error of 35.2~cm, 3.0~cm above Simple-24 ($p=0.23$). One check required that the control should lose no more than 3 points on the dense scans of FOR-instanceV2 with a fixed network, and it lost 6.8. The control had therefore failed this check. We report this because it could mean that the control was not trained as well as possible. OROS-3D itself lost 5.1 points.

\section{Full results at the 12 sites}
\label{app:results}
Table~\ref{tab:full} lists the models of the original comparison at the three densities. The results of JEPA-24 and continued ForPT at the 12 sites are in Table~\ref{tab:newsites} and Section~\ref{sec:contforpt}. The column ``Same'' compares each terrain model with a reference made from equally thinned ground points. This value is much smaller than the main measure, because it leaves out the error caused by the missing points.

\begin{table}[!htbp]
  \centering
  \caption{\textbf{Models of the original comparison at the 12 sites.} Steep IoU of the ground class (\%) and steep RMSE (cm, median of the sites in brackets), as mean $\pm$ standard deviation of the fine-tuning or final-layer runs (number of runs in brackets after the name; each network was pretrained once). ``Same'' is the RMSE against a reference thinned in the same way. Speed is in points per second (k: thousand) at full density without building the terrain model, with peak graphics memory in GB. ``Thinned'' and ``standard'' are the two kinds of fine-tuning; the early model and the network without pretraining had the standard kind. No standard deviation is given for ``Same'' and for single runs. Bold marks the best value among the models in this table.}
  \label{tab:full}
  \resizebox{\textwidth}{!}{%
  \begin{tabular}{@{}l@{\;\;}c@{\;\;}cc@{\;\;}cc@{\;\;}ccc@{\;\;}c@{}}
    \toprule
    & & \multicolumn{2}{c}{\textbf{Full density}} & \multicolumn{2}{c}{\textbf{8 points/m$^2$}} & \multicolumn{3}{c}{\textbf{4 points/m$^2$}} & \textbf{Speed (memory)} \\
    \cmidrule(lr){3-4}\cmidrule(lr){5-6}\cmidrule(lr){7-9}\cmidrule(l){10-10}
    \textbf{Model (runs)} & \textbf{Params} & \textbf{Steep IoU}\,$\uparrow$ & \textbf{RMSE}\,$\downarrow$ & \textbf{Steep IoU}\,$\uparrow$ & \textbf{RMSE}\,$\downarrow$ & \textbf{Steep IoU}\,$\uparrow$ & \textbf{RMSE (median)}\,$\downarrow$ & \textbf{Same}\,$\downarrow$ & \textbf{pts/s (GB)} \\
    \midrule
    \emph{Perfect labels} & --- & \emph{100.0} & \emph{0.00} & \emph{100.0} & \emph{15.14} & \emph{100.0} & \emph{25.53 (23.1)} & \emph{0.00} & --- \\
    \subrule
    Classical filter~\citep{zhang2003pmf} & --- & 80.16 & 16.64 & 79.26 & 86.79 & 74.66 & 132.97 (62.6) & 20.48 & CPU \\
    No pretraining (1) & 12.4M & 64.14 & 179.77 & 50.63 & 169.64 & 39.27 & 190.20 (162.6) & 171.09 & 871k (1.15) \\
    \subrule
    ForPT standard (3) & 12.4M & 90.30{\scriptsize$\pm$0.10} & 13.65{\scriptsize$\pm$1.89} & 89.17{\scriptsize$\pm$0.23} & 26.28{\scriptsize$\pm$1.12} & 85.01{\scriptsize$\pm$0.42} & 60.25{\scriptsize$\pm$2.70} (30.8) & 42.61 & 850k (1.15) \\
    ForPT thinned (3) & 12.4M & 90.65{\scriptsize$\pm$0.27} & 12.50{\scriptsize$\pm$0.93} & 89.87{\scriptsize$\pm$0.12} & 26.55{\scriptsize$\pm$0.81} & 88.43{\scriptsize$\pm$0.17} & 36.51{\scriptsize$\pm$0.38} (28.9) & 17.30 & 837k (1.15) \\
    MALiBU3D fixed network (1) & 46.2M & 89.42 & 14.20 & 87.11 & 28.34 & 83.03 & 47.68 (37.0) & 30.28 & 439k (3.80) \\
    MALiBU3D standard (3) & 46.2M & 89.60{\scriptsize$\pm$0.10} & 13.87{\scriptsize$\pm$1.38} & 88.08{\scriptsize$\pm$0.37} & 26.46{\scriptsize$\pm$2.92} & 85.91{\scriptsize$\pm$0.70} & 49.11{\scriptsize$\pm$10.77} (44.4) & 24.48 & 419k (3.79) \\
    MALiBU3D thinned (3) & 46.2M & 89.76{\scriptsize$\pm$0.21} & 15.25{\scriptsize$\pm$1.73} & 88.49{\scriptsize$\pm$0.19} & 26.15{\scriptsize$\pm$1.07} & 87.20{\scriptsize$\pm$0.13} & 37.71{\scriptsize$\pm$0.41} (32.4) & 17.18 & 405k (3.79) \\
    Early simple, 40 km$^2$ (1) & 12.4M & 90.47 & 12.31 & 89.86 & 23.12 & 88.39 & 37.23 (27.3) & 16.57 & 964k (1.16) \\
    \subrule
    \rowcolor{ethsage}
    \textbf{Full-24 fixed network (1)} & 12.4M & 90.14 & 12.99 & 89.66 & 22.69 & 88.75 & 32.91 (26.9) & 13.49 & 890k (1.15) \\
    \rowcolor{ethsage}
    \textbf{Full-24 standard (3)} & 12.4M & 90.66{\scriptsize$\pm$0.05} & 13.16{\scriptsize$\pm$0.90} & 90.09{\scriptsize$\pm$0.14} & 22.22{\scriptsize$\pm$0.58} & 89.19{\scriptsize$\pm$0.18} & 32.18{\scriptsize$\pm$0.92} (\best{23.3}) & 13.04 & 894k (1.15) \\
    \rowcolor{ethsage}
    \textbf{Full-24 thinned (3)} & 12.4M & 90.79{\scriptsize$\pm$0.22} & 12.77{\scriptsize$\pm$3.39} & \best{90.28}{\scriptsize$\pm$0.10} & 21.42{\scriptsize$\pm$0.95} & \best{89.55}{\scriptsize$\pm$0.11} & 31.75{\scriptsize$\pm$0.50} (27.5) & 12.34 & 904k (1.15) \\
    \subrule
    \rowcolor{ethsage}
    \textbf{Simple-24 fixed network (1)} & 12.4M & 90.13 & 14.42 & 89.53 & 24.50 & 88.49 & 36.69 (27.6) & 15.56 & 904k (1.15) \\
    \rowcolor{ethsage}
    \textbf{Simple-24 standard (3)} & 12.4M & 90.69{\scriptsize$\pm$0.16} & 12.66{\scriptsize$\pm$1.47} & 90.08{\scriptsize$\pm$0.09} & 21.65{\scriptsize$\pm$1.15} & 89.23{\scriptsize$\pm$0.09} & 32.77{\scriptsize$\pm$1.34} (25.5) & 11.88 & 908k (1.15) \\
    \rowcolor{ethsage}
    \textbf{Simple-24 thinned (3)} & 12.4M & \best{90.86}{\scriptsize$\pm$0.03} & 13.03{\scriptsize$\pm$1.74} & 90.21{\scriptsize$\pm$0.12} & 21.29{\scriptsize$\pm$0.79} & 89.35{\scriptsize$\pm$0.17} & 31.95{\scriptsize$\pm$1.17} (24.8) & 12.09 & 888k (1.15) \\
    \subrule
    Full-8 fixed network (1) & 12.4M & 90.01 & 14.81 & 89.50 & 22.73 & 88.65 & 33.66 (25.5) & 13.95 & 911k (1.15) \\
    Full-8 standard (3) & 12.4M & 90.58{\scriptsize$\pm$0.07} & 13.09{\scriptsize$\pm$0.83} & 90.15{\scriptsize$\pm$0.07} & 21.85{\scriptsize$\pm$0.43} & 89.33{\scriptsize$\pm$0.10} & 32.80{\scriptsize$\pm$0.80} (28.2) & 12.31 & 871k (1.15) \\
    Full-8 thinned (3) & 12.4M & 90.77{\scriptsize$\pm$0.08} & \best{11.67}{\scriptsize$\pm$0.59} & 90.22{\scriptsize$\pm$0.07} & 21.16{\scriptsize$\pm$0.22} & 89.34{\scriptsize$\pm$0.09} & 32.43{\scriptsize$\pm$0.62} (28.8) & 12.10 & 868k (1.15) \\
    \subrule
    Simple-8 fixed network (1) & 12.4M & 89.87 & 16.06 & 89.47 & 24.71 & 88.60 & 36.52 (27.1) & 13.31 & 884k (1.15) \\
    Simple-8 standard (3) & 12.4M & 90.69{\scriptsize$\pm$0.09} & 12.76{\scriptsize$\pm$0.44} & 90.25{\scriptsize$\pm$0.11} & 21.68{\scriptsize$\pm$0.48} & 89.31{\scriptsize$\pm$0.11} & 32.88{\scriptsize$\pm$0.55} (28.0) & 13.36 & 877k (1.15) \\
    Simple-8 thinned (3) & 12.4M & 90.81{\scriptsize$\pm$0.08} & 11.68{\scriptsize$\pm$0.82} & 90.26{\scriptsize$\pm$0.04} & \best{20.96}{\scriptsize$\pm$0.46} & 89.38{\scriptsize$\pm$0.24} & \best{31.62}{\scriptsize$\pm$0.50} (26.8) & \best{11.83} & 843k (1.15) \\
    \bottomrule
  \end{tabular}}
\end{table}

\section{Training on sparse scans, use on dense scans}
\label{app:forest}
In one test on FOR-instanceV2 we fine-tuned the models on 10\,\% of the labels, thinned to 12--28 points per square metre, and then applied them to the dense scans (Fig.~\ref{fig:forest}c and Table~\ref{tab:forest}, third group). The scores vary strongly between runs. OROS-3D reaches 50.4 to 74.2\,\% and ForPT 53.2 to 69.9\,\%, with nearly equal means (62.6 and 62.9\,\%). The 8-epoch models reach 79 to 80\,\%, but this is no real advantage. The models had seen no scan of this density during fine-tuning, and a simple remedy is to thin the dense scan before the model is applied.

We tested this remedy under a plan fixed in advance for ForPT and the 8-epoch models. ForPT then reaches 82.1\,\% and the 8-epoch models 81.7\,\% (full) and 81.5\,\% (simple). ForPT is thus slightly better, by 0.5 and 0.7~points (from unrounded values). We did not run this test for the 24-epoch models. It was our second attempt. The first was void under our own rule, because the reference scores varied more between passes than we had allowed; it gave the same picture. For the second attempt we set the limit from the measured spread, before we looked at any result for thinned scans.

\end{document}